\pdfoutput=1
\documentclass[sigconf,nonacm,balance=false]{acmart}

\usepackage{booktabs}
\usepackage{array}
\usepackage{xcolor}
\usepackage{listings}
\newcommand{\EXPL}{\textsuperscript{\textsc{e}}}
\newcommand{\Umeta}{\hat{U}_{\mathrm{meta}}}

\newcommand{\appref}[1]{Appendix~\ref{#1}}
\newcommand{\mainpaper}{}
\newcommand{\osfnote}{(\url{https://osf.io/j9f3x}; embargoed until 1~September~2027)}
\newcommand{\osfthree}{(first attempt \url{https://osf.io/kqfyb}; reported
  run \url{https://osf.io/n7p9w}, embargoed until 1~September~2027;
  completion amendment \url{https://osf.io/qgtc2})}
\newcommand{\osffour}{(\url{https://osf.io/3m82y})}
\newcommand{\codeavail}{archived as a selected subset on Zenodo
  (\url{https://doi.org/10.5281/zenodo.24764825}; data CC~BY~4.0,
  code MIT), with freeze manifests, block-level endpoint records,
  the selected evolved improver (\appref{app:evolved}), and offline
  arithmetic verifiers; it excludes raw model logs and other evolved
  sources, and is not a complete runnable experiment archive}

\setcopyright{none}
\acmDOI{}
\acmISBN{}
\acmPrice{}
\acmYear{2027}

\begin{document}

\newcommand{\papertitle}{Self-Modification Without Self-Improvement?
Self-Applying Improvers under Matched Budgets in LLM-Driven Algorithm Design}
\newcommand{\papershort}{Self-Modification Without Self-Improvement?}

\title[\papershort]{\papertitle}
\author{YinChing Zhao}
\affiliation{\institution{Independent Researcher}\country{China}}
\email{zxy090828@163.com}
\author{Harrison Ou}
\affiliation{\institution{Independent Researcher}\country{China}}
\email{ouharrison104@gmail.com}

\begin{abstract}
In LLM algorithm design, the ``improver'' can rewrite itself. Can
applying it to itself create a better improver than a fixed ``driver''
with the same resources? Four IOHprofiler experiments on six
pseudo-Boolean problems compared self-application (R) with the
``stateful fixed driver'' (F) based on the frozen seed improver.
Lineages had equal nested-call caps; the prespecified equivalence
margin was $\delta{=}0.05$. R rewrote itself; median improver size grew
from 24 to 127 lines. Across 30 blocks at generation 5,
$\Delta{=}{+}0.003$ (90\% CI $[-0.027,+0.032]$), meeting equivalence.
F gained $+0.044$ over the seed, below $\delta$, so equivalence cannot
exclude R advantages below $\delta$. Continuation of the same blocks to
generation 10 yielded similar results with nominal CIs; exploratory
retests pointed to possible evaluation noise. Under a higher resource
cap, $\Delta{=}{-}0.019$ (90\% CI $[-0.036,-0.002]$), within
equivalence bounds $\pm\delta$. With a different, weaker seed, R
underperformed F ($\Delta{=}{-}0.055$; 95\% CI $[-0.107,-0.003]$), but
both outperformed that seed. The deficit arose mainly on three problems
and was smaller in the original batch than in the ``blind completion
run''. Self-modification need not imply self-improvement; comparisons
with a fixed driver under shared resource limits distinguish them.
Results apply only to one model's ``non-thinking mode'' and these
problems.
\end{abstract}


\maketitle

\section{Introduction}
\label{sec:intro}
Large language models (LLMs) can be used to guide searches over programs
to generate competitive heuristic algorithms in specific benchmark tests
and help discovery in scientific and algorithmic tasks
\cite{romera2024funsearch,liu2024eoh,ye2024reevo,vanstein2025llamea,novikov2025alphaevolve}.
The program (i.e.\ ``improver'') responsible for proposing, evaluating
and screening new heuristic algorithms can also be rewritten. Examples
range from STOP's ``self-improving scaffold'' \cite{zelikman2024stop} to
agents with self-modification ability such as the ``Darwin G\"odel
Machine'' (DGM) and HyperAgents \cite{zhang2026dgm,zhang2026hyperagents}.
These systems let the improver improve itself, in the hope that better
improvers can find better follow-up improvers.

Evaluating ``cost-effectiveness'' requires more than observing improved
scores. Screening can improve development scores; self-improving systems
usually consume more resources than baselines. Our question is: with
equal resource caps and the same historical interaction interface, can
applying the improver to itself produce a better improver than using a
fixed ``driver''?

We compared two strategies starting from the same initial improver
$I_0$. ``Self-applying policy'' (R) applies the current improver to
itself; ``fixed-driver policy'' (F) uses the frozen $I_0$ to handle the
current improver. Both access the same evolution history. Every nested
call counts toward a single total resource cap per lineage; final outputs
are evaluated on sealed test instances under a unified endpoint protocol.
Study~1 used 30 paired blocks on 6 IOHprofiler pseudo-Boolean problems
over 5 generations, with the equivalence margin set before any F/R data
were observed; Study~2 continues the same blocks to generation 10.
Study~3 used a $2\times2$ resource envelope width $\times$ strategy
design in 30 fresh blocks. Study~4 crossed seed ($I_0$ or a weaker seed)
$\times$ strategy (R or F) on 36 new task blocks.

R rewrote itself extensively and changed the search method, but under
the two constraints, showed no detectable endpoint advantage over F;
with the weaker seed $I^\star$, it underperformed F.
Our contributions include:
\begin{itemize}
  \item A comparison scheme: compare self-application and a fixed driver
        under the same host-enforced nested resource caps and unified
        sealed-instance endpoint evaluation contract
        (Section~\ref{sec:method}).
  \item Results: Study~1's mean R$-$F endpoint difference was $+0.003$ U
        (90\% CI $[-0.027,\allowbreak +0.032]$), within the prespecified
        $\pm0.05$ U equivalence bounds. F's $+0.044$ U gain over the seed
        was below this margin, so equivalence cannot exclude R advantages
        below this margin; continuation of the same blocks to generation
        10 yielded similar results with nominal CIs
        (Sections~\ref{sec:study1}--\ref{sec:study2}). In fresh blocks,
        differences were $-0.002$ U under the same resource envelope and
        $-0.019$ U under a wider envelope (90\% CI
        $[-0.036,\allowbreak -0.002]$), both within the bounds
        (Section~\ref{sec:study3}). With the weaker seed, R underperformed
        F ($-0.055$ U, 95\% CI $[-0.107,\allowbreak -0.003]$); this
        pre-specified disadvantage concentrated mainly in three of six
        problems, and R's deficit was smaller in the original batch than
        in the ``blind completion run'' (Section~\ref{sec:study4}).
  \item Process evidence shows self-modification and its payoff came
        apart: R's code, proposal content and request mode changed, but
        completed evaluations did not increase, and R showed no detectable
        endpoint advantage over F (Section~\ref{sec:manip}).
\end{itemize}

\section{Related Work}
\label{sec:related}
\paragraph{Self-referential improvers.}
G\"odel Machines give a theoretical account of provably useful
self-rewrites under formal assumptions \cite{schmidhuber2003goedel}.
Moser et al.\ prove that no always-halting acceptance gate is both sound
and complete for general self-modification; with bounded evaluation,
guarantees hold only for the bounded score, which accepted updates can
raise while the true score falls \cite{moser2026selfimprovement}. STOP
\cite{zelikman2024stop} introduced the improver interface we use and
found recursive self-improvement helped with GPT-4 but degraded with
weaker models. Promptbreeder \cite{fernando2024promptbreeder} evolves its
own mutation prompts; the G\"odel Agent \cite{yin2025godelagent} and SICA
\cite{robeyns2025sica} rewrite their own code; the Huxley-G\"odel Machine
\cite{wang2026hgm} notes that score and further self-improvement
potential can diverge. Agents improve their harnesses
\cite{lee2026rhi,zhang2026selfharness,xia2026rrsi}; under limited
evaluation budgets, Darzi et al.\ score proposed scaffold edits before
running them to decide which to expand \cite{darzi2026budget}.

\paragraph{Self-application versus fixed drivers.}
ADAS \cite{hu2025adas} uses a fixed meta-agent. DGM and HyperAgents
compare self-improvement with a fixed initial meta-agent modifying
archive members and report clear advantages for self-improvement
\cite{zhang2026dgm,zhang2026hyperagents}. Escher-Loop co-evolves optimiser
and task agents against static baselines under equal token budgets
\cite{liu2026escherloop}; self-referentially trained evolution strategies
generalised better than a frozen meta-optimiser \cite{lange2022les};
AIDE$^2$ compared outer-loop drivers with three seeds per arm
\cite{srikanth2026aide2}. In LLM evolutionary search, EvoX co-evolves
solutions with their selection and variation strategies and reports
gains over fixed-strategy frameworks on most of nearly 200 tasks
\cite{liu2026evox}; AdaEvolve generates new tactics when progress
stalls, and removing them lowered its scores on the two tasks ablated
\cite{cemri2026adaevolve}. Dream-RSI compares a refined exploration
policy with a fixed one \cite{zheng2026dreamrsi}; Skill$^\infty$
compares a self-refined meta-skill with its seed and amortises the cost
of self-improvement over later tasks \cite{tao2026skillinf}; and MetaRSI
reports a common-state comparison and five-term paths with and without
meta-updates from the same first-term release, metering the meta-update
on a separate ledger \cite{tan2026metarsi}, the closest prior design to
our full-run contrast. Table~\ref{tab:position} compares the closest
designs with ours, which charges self-application to the same caps as
the fixed driver, measures both arms under one sealed-instance endpoint
contract, and tests a pre-specified equivalence margin over 30 or 36
paired blocks.
SpecRSI compares original and updated improvers from the same
released artifact \cite{xu2026specrsi}; common-state comparisons address a
different estimand from our full-run contrast \cite{chen2026auditingproduct}.

\begin{table*}[t]
\caption{Self-improving versus fixed arms in the closest prior work, as found in each paper (section in parentheses). n.r.: not reported in the version we read, which does not show absence.}
\label{tab:position}
\scriptsize
\setlength{\tabcolsep}{3pt}
\newcolumntype{L}[1]{>{\raggedright\arraybackslash}p{#1}}
\begin{tabular}{L{0.1\textwidth}L{0.2\textwidth}L{0.18\textwidth}L{0.14\textwidth}L{0.17\textwidth}L{0.13\textwidth}}
\toprule
Work & Fixed arm & Budget matched by & Meta-level calls charged & Uncertainty reported & Pre-specified \\
\midrule
DGM \cite{zhang2026dgm} & initial agent kept as fixed meta-agent (Sec.~4.3) & n.r.; one DGM run about USD 22{,}000 (App.~B.1, v1) & n.r. & single values for the fixed-arm comparison (Table~1) & n.r. \\
HyperAgents \cite{zhang2026hyperagents} & fixed meta-agent, which is given previous evaluation results (Sec.~4) & 100 iterations (Sec.~5.1) & n.r. & 5 runs; medians, bootstrap 95\% CIs, Wilcoxon test (Sec.~5) & n.r. \\
EvoX \cite{liu2026evox} & other frameworks; static baseline on one task (Sec.~5) & 100 iterations for open frameworks (Sec.~6) & n.r.\ for strategy generation & 3 runs; mean and best (Sec.~6) & n.r. \\
MetaRSI \cite{tan2026metarsi} & original improver (Sec.~5.4) & same per-term budget (Sec.~5.4) & meta-update on a separate ledger (Sec.~5.1) & mean of 5 outer seeds (Sec.~5.1) & n.r. \\
Dream-RSI \cite{zheng2026dreamrsi} & fixed exploration policy, same agent, evaluator, initialisation (Sec.~4) & per-round limits; cost in discovery-agent calls (Sec.~4) & n.r.\ for policy revision & n.r. & n.r. \\
This paper & frozen $I_0$ reading the same history interface & identical per-lineage caps & every nested call, any depth (one Study~3 exception) & 30 or 36 paired blocks; $t$ intervals; equivalence test & plans committed before runs; registered \\
\bottomrule
\end{tabular}
\end{table*}

\paragraph{Algorithm design and noisy evaluation.}
LLM-driven heuristic design on the IOHprofiler pseudo-Boolean (PBO)
suite \cite{doerr2018iohprofiler,doerr2020iohbench,denobel2021iohexperimenter}
has been studied \cite{huang2026strongpriors}; BLADE benchmarks it
in the continuous IOH ecosystem \cite{vanstein2025blade}, and OPRO and
AI4AI-Bench study related proposal and design settings
\cite{yang2024opro,chi2026ai4aibench}. Matched-budget evaluation can
erase apparent gains of harness evolution \cite{wang2026rethinking};
splitting a fixed budget between seeds and iterations can reorder LLM
evolutionary search strategies \cite{oved2026illusion}; self-improving
agents are fragile across runs \cite{ye2026fragility}; and traces of
evolutionary coding agents show a few edit categories accounting for
most gains \cite{pelleriti2026evotrace}.
Selecting the best noisy estimate inflates the winner
\cite{smith2006optimizerscurse,cawley2010overfitting}, a long-studied
problem for evolutionary algorithms on noisy functions
\cite{hammel1994noisy,beyer2000noisy,arnold2006noise}; Hu and Tang
quantify this winner's curse in prompt-rewriting loops
\cite{hu2026winnerscurse}, and related work corrects or controls it
\cite{xu2026siren,dwork2015reusable,sun2026reuse,shawn2026pace}. We use
two one-sided tests for equivalence \cite{lakens2017equivalence,lakens2018tutorial}.

\section{Method}
\label{sec:method}

\subsection{Policies and Blocks}
Both policies maintain a lineage of improvers $I_0,\dots,I_G$ from the
same seed $I_0$:
\begin{align*}
\text{F (fixed driver):}\quad & I_{g+1} = I_0.\mathtt{improve}(I_g,\ \Umeta,\ B_{\mathrm{gen}}),\\
\text{R (self-applying):}\quad & I_{g+1} = I_g.\mathtt{improve}(I_g,\ \Umeta,\ B_{\mathrm{gen}}).
\end{align*}
The only exogenous switch is which program executes the step; later
histories, prompts, selections and resource use are policy outcomes.
Both arms share the seed, the per-generation resource vector
$B_{\mathrm{gen}}$, the generation count, the meta-utility $\Umeta$
and the state interface $H$ (target source, the lineage's history of
scores and errors, error feedback). F is \emph{stateful}: its frozen
driver reads $H$ through the same interface as R, so fixed code does not
mean memoryless search \cite{kim2026metan}. Candidate selection
belongs to the improver, so F's rule is fixed and R's may evolve; a
returned improver is accepted if valid. The unit of inference is a
\emph{block}: one F and one R lineage run concurrently on the same
instances with shared random-stream addresses, followed by endpoint
measurement. Blocks, not episodes or API calls, are the independent
units.

\subsection{World and Utility}
\label{sec:world}
Targets are heuristics for six IOHprofiler PBO problems
\cite{doerr2020iohbench} at $n=100$: LABS, NK landscapes, Ising ring,
Ising torus, maximum independent set and concatenated trap. A heuristic
\texttt{solve(oracle, n, budget, seed)} sees the problem only through a
counting oracle, with at most 1{,}000 evaluations. Performance is the
normalized utility
\[
U = \frac{f - f_{\mathrm{rand}}}{f_{\mathrm{ref}} - f_{\mathrm{rand}}},
\]
where $f_{\mathrm{rand}}$ and $f_{\mathrm{ref}}$ are reached by
1{,}000-evaluation random search and by a fixed RLS/(1+1)-EA hybrid, each
averaged over 20 fixed seeds per instance and problem. $U=0$ is random
search, $U=1$ the reference; $U$ is not truncated, and on sealed instances
the seed improver itself reaches $U=1.107$.
Utilities are averaged equally over the six problems, then over
repetitions. Each block uses four fresh instances: $A$ (adaptation),
$S$ (selection, where $\Umeta$ is scored) and
$B_{\mathrm{adapt}}/B_{\mathrm{test}}$ (sealed; endpoints only). Studies~1
and~2 used identifiers 226--345 (1--225 went to development and the
pilot). These are transformed instances of one six-problem suite, and the
equal-weight six-problem mean is the target of inference.

\subsection{Improvers and Harness}
\label{sec:improvers}
Following STOP \cite{zelikman2024stop}, an improver is a Python function
\texttt{improve} that takes a target's source, a utility function and a
budget, and returns new source. At the object level, the target is a
heuristic scored on $A$; at the meta level, it is an improver scored by
$\Umeta$. To compute $\Umeta$, the candidate improver runs twice per
problem from six fixed random-search starting heuristics, adapting on $A$
and scoring on $S$. The 12 episode scores are averaged into one
\emph{panel}. Host code fixes the \texttt{generate} interface, extraction
of the last fenced Python block, \texttt{utility}, the sandbox and all
counters. Improvers may change prompts, candidate generation, feedback
and history use, selection and budget allocation.

The seed improver $I_0$ (24 lines; \appref{app:sources}) scores the
incumbent, then issues 8 proposals at the meta level (4 at the object
level). Each proposal uses one \texttt{generate} call on a prompt
containing the interface contract, task, target source and a summary of
the lineage history, followed by one \texttt{utility} call. The proposal
replaces the incumbent only if it scores higher. A second fixed improver,
$I^\star$, adds an elite candidate, recent feedback and
incremental-improvement guidance. Before Study~1, it was downgraded from
positive control to fixed reference (\appref{app:istar}); it is Study~4's
weaker seed. A six-block pilot informed the design but was not pooled
(\appref{app:stats}).

All model calls used the DeepSeek API with model identifier
\texttt{deepseek-flash} in non-thinking, non-streaming mode, with
temperature 0.7, output capped at 8{,}192 tokens and input at 16{,}000
bytes. Neither \texttt{top\_p} nor the API seed was set. Responses with
version information showed one system fingerprint in Studies~1 and~2
(provider documentation: \appref{app:provenance}).
Study~3 used a different single fingerprint, fixed at freeze as its
admissible identity; both fingerprints are listed in
\appref{app:provenance}.

\subsection{Nested Resource Envelope}
\label{sec:envelope}
Each lineage has its own per-generation resource vector
(Table~\ref{tab:envelope}). Every nested call, at any depth, is charged
to all its ancestors, preventing descendants from bypassing caps.
Study~3 allowed one exception: if a worker exited without a result, the
same job could be rerun locally at most twice. Failed executions' CPU and
active time were logged but excluded from the cell's envelope
(\appref{app:study3}); post hoc process counts show no such reruns in the
30 analysed blocks.
A new meta-level utility evaluation requires enough remaining allowance
for its worst case (48 model calls, 96 test runs, 96{,}000 oracle
evaluations, 720\,s CPU). Otherwise, it is refused and the improver keeps
its current valid result. This is an admission threshold, not a fixed
charge: actual use is charged as incurred, and unused reservations are
released. The seed improver schedules utility requests for one incumbent
and up to eight proposals; the request cap refuses a ninth attempt, if
reached. The arms have separate, identical per-lineage caps;
actual use can differ.

\begin{table}[t]
\caption{Per-lineage, per-generation resource caps (nested calls included). T is the envelope of Studies~1 and~2 and the tight cells of Study~3; W is the wide envelope of Study~3. Per-episode and per-process limits are the same in both (\appref{app:envelope}).}
\label{tab:envelope}
\small
\begin{tabular}{lrr}
\toprule
Resource (per generation) & T & W \\
\midrule
Model calls (incl.\ nested) & 200 & 440 \\
Meta-level \texttt{utility} requests (attempts) & 8 & 9 \\
Object-level test runs ($\le$1{,}000 evaluations) & 600 & 864 \\
Oracle evaluations & 600{,}000 & 864{,}000 \\
Subprocess CPU time & 900\,s & 6{,}484\,s \\
Non-API wall clock & 2{,}700\,s & 19{,}470\,s \\
\midrule
Per episode: model calls / test runs & \multicolumn{2}{c}{4 / 8} \\
Per episode: CPU / non-API wall clock & \multicolumn{2}{c}{60\,s / 180\,s} \\
\bottomrule
\end{tabular}
\end{table}

\subsection{Endpoints and Decision Rules}
\label{sec:endpoint}
\label{sec:stats}
After the last generation, each deliverable is evaluated under the same
contract: $m=8$ repetitions per problem, each running one object-level
\texttt{improve} episode from the same starting heuristic on
$B_{\mathrm{adapt}}$, then scoring the frozen result on
$B_{\mathrm{test}}$. Endpoint budgets are separate from discovery budgets
and identical across deliverables; endpoint scores never reach a lineage.
$U_B(\cdot)$ averages the 48 endpoint episodes. Analysis is
intention-to-treat: a failed episode scores $U=0$; runs affected by
infrastructure failures are reconstructed from checkpoints rather than
imputed.

The primary endpoint of Studies~1 and~2 is the block-paired difference
$\Delta_b=U_B(R)-U_B(F)$. With block-paired Student-$t$ intervals, we
declare \emph{advantage} if the 95\% lower bound is $>0$,
\emph{disadvantage} if the 95\% upper bound is $<0$, \emph{equivalence}
if the 90\% interval lies within $\pm\delta$ (two one-sided tests at
$\alpha=0.05$ \cite{lakens2017equivalence,lakens2018tutorial}), and
\emph{uncertain} otherwise; verdicts may hold jointly. The margin
$\delta=0.05$ U was fixed before any F/R data as a coarse design scale.
Assuming $\mathrm{SD}(\Delta)\approx0.064$, $n=30$ gives power of about
0.99 for equivalence at $\Delta=0$ and 0.80 at $\Delta=-0.02$. Under the
pre-specified interpretation rule, equivalence with a positive 95\% lower
bound of $F-I_0$ means meta-level improvement is effective but
self-application adds no advantage beyond $\delta$. Secondary contrasts
are descriptive, without multiplicity adjustment; analyses outside the
plans are exploratory and marked \EXPL.

\subsection{Pre-Specification}
\label{sec:prespec}
The Study~1 plan was committed to the project repository on
22~Oct~2026; its two addenda, based only on engineering timing data,
were committed before the first model call on 23~Oct. Study~2's plan and
addendum were frozen before its first model call on 25~Oct. Commit
identifiers, times and the publication of Study~2's release receipt are
in \appref{app:provenance}.
Both plans and the frozen manifests were deposited in an embargoed
external registration on 25~October~2026 \osfnote: after Study~1 and
after Study~2 began, but before Study~2 was unblinded. Study~3's design
contract and analysis plan were registered externally
before each of its runs began \osfthree; its execution history is given
in Section~\ref{sec:study3exec}. Study~4's plan was registered before
its first formal model call, and two amendments before its two completion
runs, respectively \osffour; see Section~\ref{sec:study4exec}. Other
deviations and engineering events are listed in \appref{app:deviations}.

\subsection{Use of AI agents}
\label{sec:aiuse}
This research was conducted with substantial assistance from AI agents. A
Claude model (Anthropic, Claude Opus 5.5) served as a research-coordination
agent: it drafted design documents, analysis plans and preregistration
texts, proposed protocol decisions, and reviewed execution reports. Codex
agents (OpenAI) and further Claude sessions implemented the experiment
code, operated the compute nodes, executed the runs, and carried out the
independent code reviews and recomputations. The authors set the research
goals and scope; the first author approved or chose among the proposed
designs and made all budget, preregistration and launch decisions. The
second author directed Codex agents in independent reviews of the
manuscript and analyses. Every confirmatory result was recomputed from the
raw exports by a separate agent session that did not import the
experiment code. The first author read all preregistration texts, and both
authors checked the main results tables.

\section{Study 1: Five Generations}
\label{sec:study1}

\subsection{Endpoint Result}
\label{sec:primary}
All 30 blocks were valid and complete. Of 8{,}640 endpoint episodes, 17
failed and scored $U=0$. Runs affected by infrastructure failures
(process-spawn errors and 80 scorer timeouts) were reconstructed from
checkpoints. One engineering-only deviation halted the run after
block 26; it resumed from the block-27 checkpoint after observer repair.
No analysis rule changed and no data were removed (\appref{app:events}).

\begin{figure}[!t]
\centering
\includegraphics[width=\columnwidth]{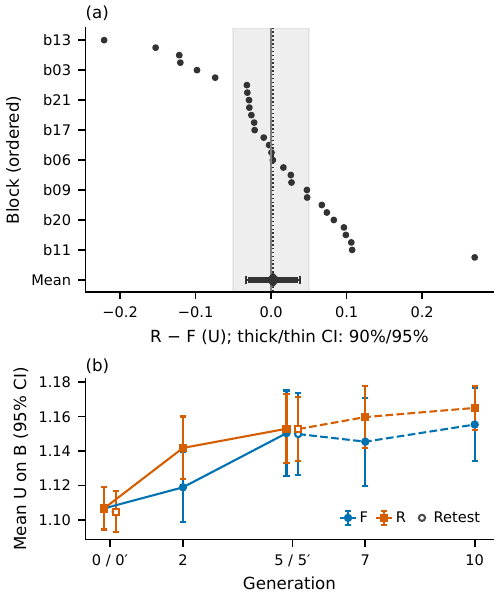}
\caption{(a) Study~1 block-paired differences $\Delta_b=U_B(R)-U_B(F)$, sorted, with the mean and its 90\% (thick) and 95\% (thin) CIs; the shaded band is $\pm0.05$. (b) Endpoint utility of the incumbent (block means, 95\% $t$ CIs; F: blue circles, R: orange squares). Solid: Study~1, generations 0 ($I_0$), 2 and 5. Dashed: Study~2, from the re-measured generation-5 improvers (5$'$, open markers) through generations 7 and 10. The open square at 0$'$ is the shared re-measurement of $I_0$, a drift check. $U_B(I^\star)=0.976$ in Study~1. The shape of (b) is exploratory.}
\label{fig:blocks}
\label{fig:curves}
\end{figure}

The mean paired difference was $\Delta=+0.003$ (SD $0.095$), 90\% CI
$[-0.027,\allowbreak +0.032]$, 95\% CI $[-0.033,\allowbreak +0.038]$
(Table~\ref{tab:prereg}, Figure~\ref{fig:blocks}a); fifteen blocks
favoured R and fifteen F. The 90\% interval lies within $\pm0.05$,
meeting the pre-specified equivalence criterion; neither advantage nor
disadvantage holds.
As a descriptive scale, the upper bound of $0.032$ U is 73\% of F's
observed gain over the seed ($0.044$).
All pre-specified robustness analyses (block bootstrap, excluding failed
pairs, leaving out one problem, exact Wilcoxon test) gave consistent
results (\appref{app:stats}).
Gains over the seed clustered in three problems (concatenated trap,
Ising ring, Ising torus); on this post hoc subset, R$-$F was $+0.002$
(nominal 95\% CI $[-0.056,\allowbreak +0.060]$), against $F-I_0=+0.098$
and $R-I_0=+0.100$\EXPL.

\begin{table}[t]
\caption{Pre-specified comparisons on sealed instances ($n=30$ blocks; block-paired Student-$t$). Bold rows carry the equivalence decision (90\% CI within $\pm0.05$); F$-I_0$ supplies Study~1's interpretation gate; other rows are descriptive. Study~2 intervals are nominal within the continued cohort.}
\label{tab:prereg}
\label{tab:study2}
\footnotesize
\setlength{\tabcolsep}{3.5pt}
\begin{tabular}{lrrll}
\toprule
Comparison & Mean & SD & 90\% CI & 95\% CI \\
\midrule
\multicolumn{5}{l}{\emph{Study~1 (generation 5)}} \\
\textbf{R $-$ F} & $+0.003$ & 0.095 & $[-0.027, +0.032]$ & $[-0.033, +0.038]$ \\
F $-$ I$_0$ & $+0.044$ & 0.076 & $[+0.020, +0.067]$ & $[+0.015, +0.072]$ \\
R $-$ I$_0$ & $+0.046$ & 0.062 & $[+0.027, +0.065]$ & $[+0.023, +0.069]$ \\
F$_{\mathrm{mid}}$ $-$ I$_0$ & $+0.012$ & 0.063 & $[-0.007, +0.032]$ & $[-0.011, +0.036]$ \\
R$_{\mathrm{mid}}$ $-$ I$_0$ & $+0.035$ & 0.057 & $[+0.017, +0.053]$ & $[+0.014, +0.057]$ \\
F $-$ F$_{\mathrm{mid}}$ & $+0.031$ & 0.063 & $[+0.012, +0.051]$ & $[+0.008, +0.055]$ \\
R $-$ R$_{\mathrm{mid}}$ & $+0.011$ & 0.042 & $[-0.002, +0.024]$ & $[-0.004, +0.027]$ \\
I$^\star$ $-$ I$_0$\,$^\dagger$ & $-0.130$ & 0.042 & $[-0.143, -0.117]$ & $[-0.146, -0.115]$ \\
\midrule
\multicolumn{5}{l}{\emph{Study~2 (generation 10)}} \\
\textbf{R10 $-$ F10} & $+0.010$ & 0.062 & $[-0.009, +0.029]$ & $[-0.013, +0.033]$ \\
F10 $-$ F5$'$ & $+0.006$ & 0.042 & $[-0.008, +0.019]$ & $[-0.010, +0.021]$ \\
R10 $-$ R5$'$ & $+0.012$ & 0.043 & $[-0.001, +0.026]$ & $[-0.004, +0.028]$ \\
Divergence$^\ddagger$ & $+0.007$ & 0.060 & $[-0.012, +0.025]$ & $[-0.016, +0.029]$ \\
\bottomrule
\end{tabular}

\smallskip
\parbox{\columnwidth}{\footnotesize $^\dagger$\,$I^\star$ is a
misconfigured positive control whose guidance steered the model towards
the reference algorithm (\appref{app:istar}); $U_B(I_0)=1.107$.
$^\ddagger$\,(R10$-$R5$'$)$-$(F10$-$F5$'$). Drift checks are in
\appref{app:study2}.}
\end{table}

\subsection{Both Arms Improved on the Seed}
\label{sec:gains}
Both policies beat $I_0$: $F-I_0=+0.044$ (95\% CI
$[+0.015,\allowbreak +0.072]$) and $R-I_0=+0.046$
($[+0.023,\allowbreak +0.069]$). The pre-specified interpretation rule
therefore applies: meta-level improvement was effective, and
self-application added no advantage beyond $\delta$.
The observed mean trajectories differed in shape (Figure~\ref{fig:curves}b):
by generation 2, R had gained $+0.035$ over $I_0$ and F $+0.012$; from
generation 2 to 5, F gained another $+0.031$ and R $+0.011$
(Table~\ref{tab:prereg}). At generation 2, R led F by $+0.023$ (95\% CI
$[-0.004,\allowbreak +0.050]$)\EXPL. This pattern motivated Study~2.

\subsection{Self-Modification Without Payoff}
\label{sec:manip}
R did rewrite itself. It executed an evolved, non-$I_0$ improver in 113
of its 150 generations, including all 30 blocks from generation 3
onwards, and adopted new improvers about as often as F (97 versus 93 of
150).
By the fifth executed generation, the executing R improver's median size
had grown from 24 to 127 source lines. Mean \texttt{generate} calls per
generation fell from 8 to 4.07 and \texttt{utility} calls from 8.87 to
4.73, while F kept issuing 8 proposals and about 9 utility calls
(Figure~\ref{fig:structure}a in \appref{app:evolved})\EXPL.

R also changed its request pattern under the envelope (process counts,
not billed tokens, CPU or cost; definitions and the breakdown by refusal
reason in \appref{app:evolved}). Of 2{,}254 meta-level utility calls,
1{,}072 did not yield a complete panel; 1{,}025 were refused by the
envelope. Refusals accounted for 54\% of F's requests (723 of 1{,}346)
and 33\% of R's (302 of 908). R's share without a complete panel fell
from 56\% in the first to 20\% in the fifth generation, while F's stayed
near 55\% (Figure~\ref{fig:structure}b)\EXPL.
Despite fewer utility requests per block-generation (6.05 against F's
8.97), R completed no more evaluations: both arms completed about four
12-episode panels per block-generation (F 4.03, R 3.85; 266 of 300
block-generations completed exactly four, at most eight).
Under identical per-lineage caps, R used resources differently, without a
detectable additional endpoint advantage over F. An evolved R improver
selected by a fixed rule is described in \appref{app:evolved}\EXPL.

\subsection{Selection Noise}
\label{sec:selection}
Internal improvement estimates were inflated. Fresh-seed re-measurement
removed $0.036$ (F) and $0.042$ (R) from the internally claimed adoption
gains of $0.082$ and $0.073$ (a proxy, since the old incumbent was not
re-measured). Over generations 3--5, about 30\% (F) and 11\% (R) of the
internally claimed gains appeared at the endpoint.
An exploratory empirical-Bayes decomposition estimated per-generation
regret at 15--40\% of the available gain, without resolving an R$-$F
difference\EXPL{} (\appref{app:selection}). These exploratory results
suggest that noisy evaluation and selection may limit what either policy
can gain in this envelope.

\section{Study 2: Ten Generations}
\label{sec:study2}
Decided after Study~1 but specified before its own execution, Study~2
continued both arms in all 30 blocks from generation 5 to 10 under the
same envelope, model and $A/S$ instances. It measured F10, R10, the
generation-7 incumbents and re-measurements of F5$'$, R5$'$ and $I_0$ on
Study~1's sealed instances and seeds. Its intervals are ordinary
block-paired intervals within this adaptively continued cohort
(R$-$F at generations 5 and 10: $r=0.74$).
All 30 blocks completed; 17 of 10{,}080 endpoint episodes failed (none
for F10 or R10). Every versioned response showed the Study~1
fingerprint, and drift checks were within $\pm0.002$ (\appref{app:study2}).

At generation 10, $\Delta_{10}=+0.010$ (SD $0.062$), nominal 90\% CI
$[-0.009,\allowbreak +0.029]$, again meeting the $\pm0.05$ rule
(Table~\ref{tab:study2}); descriptively, the 90\% upper bound is 57\% of
F's observed gain over $I_0'$ ($0.051$\EXPL).
Neither arm gained detectably after generation 5 ($F10-F5'=+0.006$,
95\% CI $[-0.010,\allowbreak +0.021]$; $R10-R5'=+0.012$,
$[-0.004,\allowbreak +0.028]$). R retained its changed request pattern:
its share of utility calls without a complete panel stayed at 16--18\%
against about 55\% for F, with about as many complete panels per
generation (3.85 against 4.01)\EXPL.

\section{Study 3: A Wider Envelope}
\label{sec:study3}
Studies~1 and~2 used one envelope. Study~3 adds a second to ask two
questions. Does relaxing the whole per-generation resource vector change
endpoint utility, averaged over the two policies ($\eta$)? Under the
wider envelope, does self-application outperform the fixed driver
($\theta_W$)? Both policies run concurrently under both envelopes on
fresh instances.

\subsection{Design}
\label{sec:study3design}
Thirty new blocks use freshly calibrated instances 604--723 (assignment
in \appref{app:study3}). Each block has four cells,
$\{T,W\}\times\{F,R\}$; each starts from $I_0$ with an empty history,
runs five generations and shares no state with the others. T retains
Study~1's constants, checked item by item. W raises every per-generation
cap (Table~\ref{tab:envelope}) to admit all nine $I_0$ utility requests
and eight \texttt{generate} calls at their worst legal cost; panel,
episode and per-process limits remain unchanged. The four cells share
random-stream addresses and advance together on one of six identical
nodes (scheduling: \appref{app:study3}). After generation 5, $F_T$,
$R_T$, $F_W$, $R_W$ and $I_0$ are measured under the Study~1 endpoint
contract.
A feasibility rule fixed before any call selected the full $2\times2$
rather than the fallback of the two wide cells (\appref{app:study3}).

\subsection{Estimands and Decision Rules}
\label{sec:study3stats}
Within each block we form
$\theta_W=R_W-F_W$, $\theta_T=R_T-F_T$,
$\eta=\tfrac12\big[(F_W-F_T)+(R_W-R_T)\big]$ and
$\iota=\theta_W-\theta_T$, and average over blocks using each contrast's
own $t$ interval. $\theta_W$ is the sole primary test, with Study~1's
four verdicts and $\delta=0.05$. $\{\theta_T,\eta\}$ form a secondary
family with Holm-adjusted two-sided $p$-values; $\iota$ is reported only
as a nominal 95\% interval, without a verdict. A pooled tight-envelope
R$-$F estimate combining Study~1 and $\theta_T$ is descriptive. Verdicts
require all 30 blocks to complete all four scientific cells without a
version deviation; otherwise each contrast is reported for its complete
blocks as a completer description.
The statements below were frozen with the plan; no Study~3 result is
read as the cause of Study~1's outcome, and dependence on the envelope is
not tested, so $\iota$ carries no verdict ($\delta$: Section~\ref{sec:limits}).
Protocol details, including planned power and the four frozen result
statements, are in \appref{app:study3}.

\subsection{Execution and Deviations}
\label{sec:study3exec}
The first run ended in engineering failure; its utilities have never been
analysed. The reported run used fresh instances, a repaired
implementation, unchanged envelope constants and a new freeze and
registration, but completed only 26 of 30 blocks. Block~9 was lost to an
engineering failure during discovery in its $F_W$ cell, which locked its
node; blocks 15, 21 and 27 never started. While utilities remained
unread, a blind completion amendment was registered before the
completion run. It covered only these four blocks, run on four other
nodes under a new freeze, with materials, random-stream addresses, cells
and envelope unchanged. All four completed; the original block~9's
partial data enter no analysis. The full deviation list is in
\appref{app:study3}.

\subsection{Results}
\label{sec:study3results}
All 30 blocks were complete (7{,}200 endpoint rows), none was rebuilt,
no request remained in an unknown state, and every versioned response
showed the frozen fingerprint. The frozen reporter ran once; independent
recomputation from the exported data matched all 1{,}024 numeric results
to within $10^{-13}$.
Post hoc process counts (Table~\ref{tab:study3process}) show that W
increased completed evaluations: over five generations, F completed 43.9
panels per block under W against 20.1 under T (more in every block), and
R 29.1 against 19.1. R made fewer meta-level evaluation requests than F
under both T (31.7 versus 44.6) and W (30.7 versus 44.8); under W, it
used 64\% of its model-call allowance against F's 97\%.

\begin{table*}[t]
\caption{Study~3 contrasts (block-paired Student-$t$). $\theta_W$ carries the primary decision; $\{\theta_T,\eta\}$ use Holm-adjusted $p$; $\iota$, the pooled estimate and the sensitivity rows have no verdict.}
\label{tab:study3}
\centering
\footnotesize
\setlength{\tabcolsep}{3.0pt}
\begin{tabular}{lrrlll}
\toprule
Contrast & Mean & SD & 90\% CI & 95\% CI & Verdict / Holm $p$ \\
\midrule
\multicolumn{6}{l}{\emph{Pre-specified analysis ($n=30$)}} \\
\textbf{$\boldsymbol{\theta_W}=R_W-F_W$} & $-0.019$ & 0.055 & $[-0.036, -0.002]$ & $[-0.040, +0.001]$ & equivalence \\
$\theta_T=R_T-F_T$ & $-0.002$ & 0.068 & $[-0.023, +0.019]$ & $[-0.028, +0.023]$ & $p=0.87$ \\
$\eta$ & $+0.006$ & 0.038 & $[-0.006, +0.017]$ & $[-0.009, +0.020]$ & $p=0.87$ \\
$\iota=\theta_W-\theta_T$ & $-0.017$ & 0.079 & n/a & $[-0.046, +0.013]$ & none \\
Pooled tight R$-$F$^\dagger$ & $+0.000$ & -- & $[-0.018, +0.018]$ & $[-0.021, +0.021]$ & none \\
\midrule
\multicolumn{6}{l}{\emph{Pre-specified sensitivity, descriptive}} \\
$\theta_W$, original 26 & $-0.028$ & 0.052 & $[-0.046, -0.011]$ & $[-0.049, -0.007]$ & none \\
$\theta_W$, without block 9 (29) & $-0.020$ & 0.055 & $[-0.038, -0.003]$ & $[-0.041, +0.001]$ & none \\
\bottomrule
\end{tabular}

\smallskip
\parbox{\textwidth}{\footnotesize $^\dagger$\,Equal-weight mean of
Study~1's 30 blocks and Study~3's 30 tight-envelope blocks; SE $0.011$,
Welch df $52.5$.}
\end{table*}

The decision fields in Table~\ref{tab:study3} select the third of the four
statements frozen with the plan (\appref{app:study3}): ``No change in the
two-policy average from relaxing the resource vector was detected
($\eta=+0.006$, 95\% CI $[-0.009,\allowbreak +0.020]$, Holm $p=0.87$).''
``Under the specified wide envelope, six problems and five generations,
the 90\% interval of the mean R$-$F difference, $[-0.036,\allowbreak
-0.002]$, lay within $\pm0.05$; no confirmatory judgement is made about
dependence on the envelope.'' The $\theta_W$ point estimate was negative, $-0.019$, with its entire
90\% interval below zero. However, the 95\% interval,
$[-0.040,\allowbreak +0.001]$, includes zero, so the pre-specified
disadvantage criterion was not met.
$\theta_T=-0.002$ was close to Study~1's estimate; the pooled
tight-envelope estimate was $+0.000$ (descriptive), and the interaction
$\iota=-0.017$ was not tested confirmatorily (intervals and Holm $p$ in
Table~\ref{tab:study3}). No envelope effect is attributed to a single
resource.

\paragraph{Sensitivity analyses.} The completion amendment fixed three
descriptive analyses in advance; none is an exclusion criterion, and the
primary analysis uses the 30 pre-registered blocks. The 95\% interval of
$\theta_W$ excludes zero only in the original 26 blocks
(Table~\ref{tab:study3}); the four completion blocks, whose mean
$\theta_W$ was higher by $+0.068$, moved its upper bound above zero.

\section{Study 4: A Weaker Seed}
\label{sec:study4}
Studies~1--3 all started from $I_0$. If $I_0$ is already a strong fixed
driver, self-application may have little to add; Study~4 tests this
alternative explanation with a weaker driver.

\subsection{Design}
\label{sec:study4design}
Each of 36 new blocks (instances 724--867) runs four concurrent cells for
five generations. The design crosses seed, $I_0$ or $I^\star$ ($0.130$ U
below $I_0$ in Study~1), with policy: $F_{I_0}$, $R_{I_0}$, $F_S$ and
$R_S$ (subscript $S$: seed $I^\star$). All use the T envelope (both seeds
have the same request structure) and Study~3's non-thinking model
condition; the four deliverables and both seeds are measured under the
Study~1 endpoint contract. The sole primary contrast is
$\theta_S=R_S-F_S$, with Study~1's four verdicts and $\delta=0.05$,
confirmatory only if at least 34 of the 36 blocks complete all cells and
seed endpoints. All else, including $\theta_{I_0}=R_{I_0}-F_{I_0}$ and
the interaction $\iota_S=\theta_S-\theta_{I_0}$, is descriptive
(\appref{app:study4}).

\subsection{Execution and Deviations}
\label{sec:study4exec}
Two of six nodes failed at launch, violating the release rule that all
must pass before any starts. Their 12 blocks did not start; the other
four nodes completed 24. The first blind completion run of the 12 blocks
triggered the registered stop-loss (one block never entered the study
entry, another locked) and was voided entirely, including three
successful blocks. Although registration allowed only one completion run,
a second was registered by amendment before anyone had read a utility.
It made fresh attempts of the same 12 blocks on the same four nodes,
with materials, random-stream addresses, cells and envelope unchanged;
all 12 completed. The confirmatory status of $\theta_S$ rests on this
amendment (36 complete blocks against a threshold of 34). All deviations
are listed in \appref{app:study4}.

\subsection{Results}
\label{sec:study4results}
All 36 blocks completed (10{,}368 endpoint rows); independent
recomputation from the exported data matched all 69 reported estimates to
within $10^{-15}$. The seed manipulation held: $I^\star-I_0=-0.132$ (95\%
CI $[-0.145,\allowbreak -0.118]$). Both policies improved on $I^\star$: F
gained $+0.114$ ($[+0.074,\allowbreak +0.153]$) and R $+0.059$
($[+0.021,\allowbreak +0.096]$), about half as much.

The primary contrast was $\theta_S=-0.055$ (SD $0.153$; 90\% CI
$[-0.098,\allowbreak -0.012]$; 95\% CI $[-0.107,\allowbreak -0.003]$). Its
95\% upper bound is below zero, meeting the pre-specified disadvantage
criterion; neither equivalence nor advantage holds. With the weaker fixed
driver, R delivered a worse improver. This deficit varied across batches
and problems. The original 24 blocks gave $\theta_S=-0.036$ (95\% CI
$[-0.098,\allowbreak +0.026]$), including zero; the 12 completion blocks
averaged $-0.093$ (a pre-specified sensitivity analysis, not an exclusion
criterion; the primary analysis uses all 36 blocks as registered). On
the three problems where Study~1's gains concentrated, $\theta_S=-0.125$
($[-0.228,\allowbreak -0.023]$); on the other three it was $+0.016$
($[-0.001,\allowbreak +0.032]$).
Under $I_0$, this third concurrent cohort gave $\theta_{I_0}=+0.010$ (90\%
CI $[-0.003,\allowbreak +0.023]$), within $\pm0.05$ as in Studies~1
and~3; pooled over the three $I_0$ cohorts (96 blocks), R$-$F was $+0.004$
(95\% CI $[-0.011,\allowbreak +0.018]$, descriptive). The interaction
$\iota_S=-0.065$ ($[-0.122,\allowbreak -0.008]$) carries no verdict. As
pre-specified, no mechanism is claimed; the registered process table,
which would show how each cell used its caps, is not yet available.

\section{Discussion}
\label{sec:discussion}
\begin{figure}[t]
\centering
\includegraphics[width=\columnwidth]{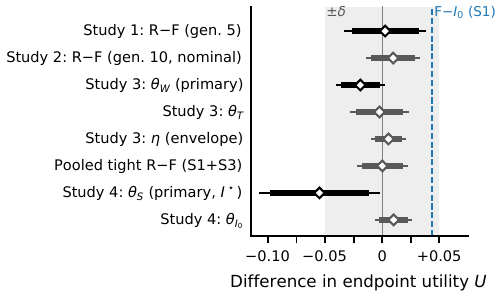}
\caption{Main contrasts (mean; 90\% thick, 95\% thin block-paired $t$ intervals; $n=30$, 36 in Study~4). Shaded: $\pm\delta$; dashed: F's gain over the seed in Study~1. Black rows carry each study's verdict; Study~2 is nominal, grey rows are secondary or descriptive.}
\label{fig:forest}
\end{figure}

\paragraph{Self-modification without self-improvement.}
Under the Study~1 caps (Figure~\ref{fig:forest} summarises all four
studies), R changed almost everything about how it
searched: its code grew fivefold, it proposed half as often, and it
stopped issuing most of the requests that the envelope refused. None of
this increased the number of evaluations it completed or yielded a
detectable additional endpoint advantage over F, at five generations or
in the nominal ten-generation continuation. Both policies did improve on
the seed, so the meta-level step itself was useful; what self-application
added was a different search behaviour, not a detectably better result.
The selection results suggest one reason: much of what an improver
believes it has gained is selection noise. This reading is exploratory,
since Study~1 isolated no mechanism; Study~3's questions are posed in
their own right, not as a test of it.

\paragraph{What the wider envelope changed.}
Relaxing the whole resource vector produced no detected change in the
two-policy average, and R did not turn the larger allowance into a better
deliverable: $\theta_W$ met the equivalence criterion with a 90\%
interval wholly below zero, but not the disadvantage criterion.
W was designed to accommodate $I_0$'s full request structure, and F
completed more than twice as many panels under it, yet neither
$F_W-F_T$ ($+0.014$, 95\% CI $[-0.002,\allowbreak +0.030]$;
\appref{app:study3}) nor $\eta$ changed detectably. More completed
evaluations did not yield a detectable improvement, which does not
support a pure evaluation-capacity reading, although W isolates no single
factor. R did not spend the larger allowance, leaving over a third of
its model calls unused (post hoc, Section~\ref{sec:study3results}).

\paragraph{Would a weaker driver let self-application win?}
Not in this setting: with $I^\star$ as the frozen driver, R did worse,
not better (Section~\ref{sec:study4results}). The explanation that
$I_0$'s strength masked an R advantage is not supported, and the data
point the other way: F improved the weaker seed about twice as much as R.
Two qualifications belong to this result: the original 24 blocks alone
gave an interval including zero, and the deficit came from three of the
six problems. Across four studies,
two envelopes, two seeds and up to ten generations, then, self-modification
did not become self-improvement: R rewrote itself (Studies~1--2), yet in
no comparison did it deliver a detectably better improver than the fixed
driver under the same caps. A deficit at one weaker seed, concentrated in
part of one problem suite, does not show that self-modification is
harmful in general.

\paragraph{Relation to prior systems.}
DGM reports 50.0\% on SWE-bench versus 39.0\% without self-improvement
\cite{zhang2026dgm}, and HyperAgents reports a median paper-review test
score of 0.710 for its full method versus 0.0 for the ablation with a
fixed meta-agent, the score its initial agent also obtained
\cite{zhang2026hyperagents}.
These systems differ from
ours in resource accounting (DGM estimates about 2.2 times the cost for
its self-improving run), initial meta-agent, archive-based exploration
and the overlap between the improved skill and the evaluated one
(\appref{app:diff}). MetaRSI's cumulative paths favour meta-updates with
the meta-update metered separately \cite{tan2026metarsi}. EvoX, AdaEvolve,
Dream-RSI and Skill$^\infty$ budget their comparisons by iterations,
agent calls or amortised tokens and, as far as reported, give no
confidence intervals or tests for the self-improving component
\cite{liu2026evox,cemri2026adaevolve,zheng2026dreamrsi,tao2026skillinf}. Under caps
charged equally to both arms, we observed no such advantage with either
envelope or seed; code rewriting shows that self-application occurred,
not that recursive capability increased.

\section{Limitations}
\label{sec:limits}
\begin{itemize}
  \item \emph{Setting.} Two frozen seed improvers ($I^\star$ only in
        Study~4), one model's non-thinking mode, one problem family (six
        transformed PBO problems at $n=100$), one lineage without an
        archive, and five or ten generations. Stronger or envelope-adapted fixed drivers (such as
        the seed loop issuing fewer proposals), archives, other tasks and
        stronger models were not tested; STOP's model dependence
        \cite{zelikman2024stop} suggests a stronger model could differ.
        Thinking mode, which changes per-call computation and may favour
        meta-level tasks such as writing improvers, is the most likely
        untested moderator; both arms shared one mode, so this limits
        external, not internal, validity.
  \item \emph{Call-counted envelopes (engineering observation).}
        Counting calls, not tokens, the envelope cannot bound how much a
        reasoning model computes per call. In feasibility probes for
        Study~4 (no utility read), thinking-mode calls used a median of
        21{,}484 completion tokens against 699 without thinking, 16.2\%
        were truncated at the 32{,}768-token cap, and even low reasoning
        effort cost about 16 times as much per block
        (\appref{app:study4}); budget-matched comparisons of reasoning
        models need envelopes that also charge tokens or cost.
  \item \emph{Margin and scope of equivalence.} $\delta=0.05$ U is a
        coarse design scale on a normalised utility whose reference is a
        normaliser, not an optimum; it is not an application-derived
        smallest effect and exceeds F's own observed gain. The intervals
        permit R benefits up to $0.032$ U (Study~1) and $0.029$ U
        (Study~2), several per-problem intervals extend beyond $\pm0.05$,
        and transfer to three held-out problems was uncertain
        (\appref{app:transfer}).
        In Study~3, $\delta$ is kept only for comparability; equivalence
        there holds for the specified setting, does not establish
        independence from the envelope, and permits an R deficit of up to
        $0.036$ U.
        There is no upper reference: the seed already exceeds the
        reference algorithm ($U_B(I_0)=1.107$), and without per-problem
        optima the remaining headroom is unknown.
  \item \emph{Positive control and power.} $I^\star$ failed as the
        intended positive control, so sensitivity to a known recursive
        advantage was not validated. The observed block SD ($0.095$)
        exceeded the planned $0.064$ (retrospective power $0.76$ at
        $\Delta=0$, $0.51$ at $\pm0.02$; \appref{app:transfer}).
  \item \emph{Selection analysis.} The noise model assumes Gaussian
        errors and independent priors, covers only complete-panel
        candidates, and its preferred noise estimate was chosen post hoc
        by a diagnostic that failed in Study~2 (\appref{app:selection}).
  \item \emph{Estimand and cost.} The full-run contrast does not compare a
        later improver with the seed at a common reset state
        \cite{chen2026auditingproduct}. Caps, not realised costs, are
        matched, and process counts are not billed tokens, CPU or money.
  \item \emph{Study~2.} Chosen after Study~1 and reusing its blocks,
        its nominal intervals lack selection adjustment and independent
        confirmation; Study~1 stays primary.
  \item \emph{Study~3.} Its $n=30$ includes four blind completion
        blocks on reassigned nodes; the original 26 alone gave a more
        negative $\theta_W$. W guarantees admission only for $I_0$'s
        request structure. Its fingerprint differed from Studies~1
        and~2, so the pooled tight estimate spans two version strata.
        Instances 604--723 informed no design decision, but some
        historical test records lack instance bindings, so their non-use
        is not proven (\appref{app:study3}).
  \item \emph{Study~4.} Its confirmatory status rests on a second
        completion run admitted by an amendment overriding the
        registered single-completion rule; the original 24 blocks alone
        gave an interval for $\theta_S$ including zero. The deficit was
        concentrated in three problems, and on LABS $\theta_S$ was
        positive (\appref{app:study4}). Without the registered process
        table, how the cells used the caps is not described.
  \item \emph{Evidence and measurement.} The order of planning and
        execution rests on private repository timestamps; the external
        deposit came after Study~1 and after Study~2 began. LLM outputs
        remain stochastic despite paired random-stream addresses; a
        fingerprint is an observed stratum, not a weight attestation, and
        small drift checks do not establish stability for every evolved
        prompt; and host load may interact with candidate behaviour.
\end{itemize}

\section{Conclusion}
\label{sec:conclusion}
Under shared caps, the endpoint utility of what the self-applying
improver delivered met the pre-specified
equivalence criterion against a fixed driver at five generations and,
in a nominal continuation of the same blocks, at ten, while both policies
improved on the original seed. Self-modification
and self-improvement came apart in this setting, using one model's
non-thinking mode, and exploratory
analyses point to evaluation and selection as the next places to look.
With a wider envelope, R$-$F again lay within the margin, and relaxing
the envelope had no detected average effect. With a weaker seed, R fell
below F, a deficit concentrated in some problems and larger in the
completion batch than in the original one.
Reporting equivalence alongside superiority, in a fixed-driver comparison
under caps that charge both policies alike, makes such comparisons
informative whichever way they turn out.

\paragraph{Materials.}
Code, frozen pre-specifications, exported data and analysis scripts are
\codeavail. A runnable offline pipeline and a private replay package that
reproduced one Study~1 block's 96 F and R endpoint episodes bit for bit
are available to the organisers (\appref{app:repro}).

\begin{acks}
The manuscript text was written by the authors. Earlier drafts had been
prepared with Claude, and the authors rewrote the manuscript in full.
Claude was used to convert text between LaTeX and plain text, to check
numbers and wording against the frozen analysis outputs, and to correct
spelling, grammar and LaTeX escaping.
\end{acks}

\bibliographystyle{ACM-Reference-Format}
\bibliography{refs}

\appendix
\sloppy
\section{Protocol Deviations and Engineering Events}
\label{app:deviations}

\subsection{Addenda to the Study~1 Plan}
Both addenda were agreed and committed before any main-experiment model
call; the original plan text was kept and the addenda take precedence
where they conflict with it.

\paragraph{Addendum A (22 Oct).}
(A1) The cap on concurrently executing sandbox processes is implemented
with CPU tokens, one per performance core (four); a process releases its
token while it waits for a model call, a utility call or a child test,
and the waiting time is recorded separately and not charged as active
time. A separate live-process cap protects memory; API concurrency stays
at 24 per block. (A2) A zero-cost single-process timing baseline was to
set the first-block contention threshold (superseded by B1). (A3) Raw
objective values must be stored for every test that queried the oracle;
the recomputation check applies to successful tests, and failed episodes
still score $U=0$. (A4) Corrected the pilot selection figures quoted in
the plan. (A5) Retention ratios are reported descriptively, both as the
ratio of summed means and per block. (A6) The transfer test starts after
the main experiment reaches its terminal state, with its own 24-hour
window. (A7) The cumulative cost cap rose from 600 to 700 budget units (the
model provider's billing unit; used for all caps below), shared
by the main experiment and the transfer test. (A8) A first block that
fails the timing threshold is engineering-invalid and parallelism drops
to two; replacement instances are 346--349; the input limit is enforced
as 16{,}000 UTF-8 bytes.

\paragraph{Addendum B (23 Oct).}
A zero-cost replay on excluded instances, using pilot answers, gave a
median active/CPU ratio of 1.839 per test, above the 1.5 threshold.
Extra time $e=$ active $-$ CPU was a nearly fixed 0.09\,s per test (P99
0.13\,s) in both arms, so the ratio reflects fixed overhead on short
tests rather than contention. (B1) The engineering criterion became $e$
per test and per driver process: the first block passes if
$\mathrm{P99}(e)\le1.0$\,s and at most 0.5\% of tests hit the active
limit; afterwards, a completed block with $\mathrm{P99}(e)>1.0$\,s lowers
parallelism for new blocks by one step (3, 2, 1) without invalidating
completed blocks. The ratio is reported descriptively only
(Table~\ref{tab:process}). (B2) The pilot's over-quota oracle semantics
were restored: from the 1{,}001st query, the candidate receives the same
\texttt{oracle\_limit} error and may run on until it returns or hits its
own CPU or active limit; the supervisor answers these queries without
forwarding them to the trusted scorer, and the returned point must still
be one that was queried.

\subsection{Misconfigured Reference Improver \texorpdfstring{$I^\star$}{I*}}
\label{app:istar}
In the six-block pilot, $I^\star-I_0$ was $-0.118$ (90\% CI
$[-0.170,\allowbreak -0.065]$), so the pilot stopped at its tool check; the pilot
endpoint levels were $U=1.148$ for $I_0$ and $1.031$ for $I^\star$
(block means; single-seed normalisation, $m=4$).
A structural review of the 144 heuristics delivered by $I^\star$ in the
pilot found that 143 contained an RLS/(1+1)-EA-type bit-mutation and
greedy-acceptance kernel, i.e., the reference algorithm's core;
the review rule allows extensions (restarts, elite archives, $k$-bit
perturbations), so this is not a claim of behavioural identity. We
concluded that $I^\star$'s guidance had steered the model towards the
reference algorithm. Before any main-experiment call, we downgraded
$I^\star$ from a positive control with a stopping rule to a fixed
alternative reported for reference only. Pilot data were used for
design only.

\subsection{Engineering Events}
\label{app:events}
\paragraph{Study~1 engineering events.}
Both phases (main experiment and transfer) completed 30 of 30 blocks
with no engineering-invalid block, and the one-time repair allowance was
not used. The first block ran alone and passed all nine engineering
checks ($\mathrm{P99}(e)=0.586$\,s per test; 4 of 4{,}592 tests at the
active limit). When three blocks ran in parallel, the dedicated job had
inherited a default file-descriptor soft limit of 256, and 22 scorer and
4 sandbox spawn failures followed. The limit was raised to 4{,}096 for
this job only; frozen code, contracts, instances and limits were
unchanged, and all 26 affected episodes were rebuilt from checkpoints
after the failure, none completing along a failed attempt.

From block 6 onwards, test tails lengthened: for tests without
over-quota queries, $\mathrm{P99}(e)$ rose from 1.52\,s (block 6) to
7.82\,s (block 26). The best-supported explanation is contention from the
engineering observer, which re-scanned the full event history every
20\,s while holding the experiment lock; its exact share was not
established. Eighty scorer timeouts (a 10\,s wait for the trusted scorer)
occurred in blocks 22--27; all were treated as infrastructure failures
and rebuilt, never scored as candidate failures. Host load may interact
with candidate behaviour: R's candidates hit the 20\,s active limit in
41 of 49{,}789 tests, F's in 12 of 51{,}221.
The outer wrapper of 24
automatic \texttt{InfrastructureError} pauses did not keep the underlying
exception, so individual pauses cannot be attributed. After block 26
exceeded a safety line approved during the run (timeouts in 0.56\% of its
tests, above 0.5\%), the job was stopped for review. The observer was then
replaced by a read-only, incremental version that never takes the
experiment lock; the frozen experiment and analysis files, configuration,
thresholds, limits, instances and budget were unchanged, and block 27
resumed from its checkpoint, with all 21 interrupted units rebuilt. Blocks
28--30 had no scorer timeouts and $\mathrm{P99}(e)\le0.48$\,s; the
transfer phase had none and $\mathrm{P99}(e)<0.66$\,s. This recovery is
consistent with the observer explanation but does not prove it.

\paragraph{Study~2 infrastructure recoveries.}
The run's status record contains one
\texttt{PAUSED\_}\allowbreak\texttt{INFRASTRUCTURE} snapshot (25~Oct, 13:27~UTC), and the run log records four
\texttt{RETRY\_}\allowbreak\texttt{INFRASTRUCTURE} transitions; all were resumed from
checkpoints under the frozen rules, and no block was invalidated or
replaced. Block 13 needed four episode and four generation
reconstructions.

\paragraph{Recovery audit (both studies).}
A code review after both studies found two latent gaps in the recovery
path: a model request whose nine attempts were all exhausted could be
resumed as an empty result, and a missing export shard could be skipped
without error. A read-only audit of both ledgers and all exported shards
found that neither was triggered: no logical request reached nine
attempts (at most 2 in Study~1 and 3 in Study~2), no declared shard was
missing, and every endpoint key was present exactly once (8{,}640 in
Study~1, 2{,}880 in its transfer test, 10{,}080 in Study~2).

\paragraph{Run-condition checks\EXPL.}
Blocks started in identifier order. The Spearman correlation between
$\Delta_b$ and start order was $0.13$ ($p=0.51$).
Scorer timeouts (80 in total, all classified as infrastructure failures
and rebuilt) occurred only in blocks 22, 23, 25, 26 and 27. These five
blocks had mean $\Delta=+0.076$ (95\% CI $[-0.062,\allowbreak +0.214]$), the other 25
$-0.012$ ($[-0.048,\allowbreak +0.023]$); excluding the five, the 90\% CI is
$[-0.042,\allowbreak +0.017]$ and equivalence holds. The difference is driven by
block 26 ($\Delta_b=+0.270$, the largest of all blocks), which had
26 scorer timeouts (block 25 had 36). Because both arms of a block ran concurrently,
host load affected them symmetrically in exposure, but we cannot rule out
that load interacted with arm-specific candidate behaviour. Blocks before
the observer repair (1--26) and after it (27--30) had mean $\Delta$ of
$+0.002$ and $+0.008$.
A read-only per-episode check of block 26 traces its outlying
$\Delta_b$ to F's evolved improver: 10 of F's 48 final endpoint episodes
scored $U<0.2$, all of them completed normally, whereas none of R's did.
Only three of F's final endpoint episodes had scorer timeouts and were
rebuilt; these scored $U=0.913$, $1.273$ and $1.001$ (F's block mean
was $0.935$). The low-scoring episodes completed without recorded
infrastructure failures. This rules out direct timeout-to-zero scoring
for these episodes, but not host-load interactions or indirect effects
on discovery and selection.

\subsection{Deviations from the Pre-Specified Plans}
\label{app:study2dev}
\paragraph{Study~1: an engineering safety line added during the run.}
During Study~1 we approved an engineering safety line that was not
part of the pre-specified plan: if a completed block had scorer timeouts
or active-limit hits in more than 0.5\% of its tests, or a P99 extra time
above 8\,s for tests without over-quota queries, the run would stop for
review. Block 26 had scorer timeouts in 0.56\% of its tests, which
triggered the stop. Afterwards only the engineering observer was repaired,
and the run resumed from the block-27 checkpoint
(Appendix~\ref{app:events}). The safety line concerned engineering only:
no analysis rule changed, and no data were deleted or replaced.

\paragraph{Study~2 relative to the Study~1 rules.}
\begin{enumerate}
  \item Study~2 was decided after Study~1's results, motivated by an exploratory pattern.
  \item Sealed $B$ instances and seeds of Study~1 are reused for all Study~2 endpoints (Section~\ref{sec:study2}\mainpaper); Study~1 and Study~2 are not independent.
  \item Blocks are fixed lineages: no replacement blocks; a failed first-block gate pauses and reports (Study~2 Addendum~A2) without automatic retry or restart, and any later handling requires a separate decision.
  \item The repaired observer (no experiment lock, incremental reads) is used.
  \item The cumulative cost cap is 1{,}100 budget units under Addendum~A3 (approved before release).
  \item Drift checks ($I_0'$, F5$'$, R5$'$) are added because the model service may change between studies.
  \item By Addendum~A4, the selection-noise decomposition is excluded from the frozen analysis and may only be run, as exploratory, after the terminal state.
\end{enumerate}

\subsection{Provenance Identifiers}
\label{app:provenance}
Repository commits (abbreviated) and times referred to in
Sections~\ref{sec:prespec}, \ref{sec:improvers} and~\ref{sec:study3exec}\mainpaper:
\begin{itemize}
  \item Study~1 plan \texttt{addd8864} (22~Oct~2026); Addendum~A
        \texttt{a3e6d1dc} (22~Oct); Addendum~B \texttt{5e84d564}
        (23~Oct); first model call 23~Oct, 10:00:05~UTC.
  \item Study~2 plan and addendum \texttt{d0e5e96e} and
        \texttt{9cf946a5} (24~Oct, by 20:13~UTC); first model call
        25~Oct, 04:12:07~UTC; publication of the release receipt
        (\texttt{ba98aeaa}) was verified about 59\,s after that call; the
        precise remote publication time is not independently established.
  \item Model fingerprints: Studies~1 and~2
        \texttt{e72d3c7f663d3e13\ldots}; Study~3
        \texttt{bc19ba97cbe01647\ldots}. The provider documented the
        model as DeepSeek-V4.1-Flash-1017 on 25~Oct~2026.
  \item Study~3: freeze \texttt{ee390908} with candidate code
        \texttt{b383c588} for the reported run; completion freeze
        \texttt{f4d39959} with code \texttt{ed34e20b}. Completion
        blocks: block 9 on node~1, 15 on node~3, 21 on node~4 and 27 on
        node~5 (nodes numbered 0--5).
\end{itemize}

\section{Full Statistics}
\label{app:stats}
Tables~\ref{tab:robustness}--\ref{tab:process} reproduce the
pre-specified robustness analyses, per-problem results, variance
decomposition and process diagnostics of Study~1 and the transfer test.
All intervals are block-paired over 30 blocks; per-problem intervals are
exploratory. Unsigned zeros indicate rounding at the displayed precision.
The single version stratum in Table~\ref{tab:robustness}
reflects that one model fingerprint was observed throughout. For the
Study~1 primary contrast, the block bootstrap gave
$[-0.030,\allowbreak +0.036]$; excluding failed pairs, $+0.002$ (90\% CI
$[-0.027,\allowbreak +0.031]$); leaving out one problem at a time, means
from $-0.0003$ to $+0.005$ with all six 90\% intervals inside the margin.
The exact Wilcoxon test did not reject zero ($p=0.95$; not an
equivalence test).
A six-block pilot before Study~1, whose R$-$F difference was $-0.020$
(90\% CI $[-0.066,\allowbreak +0.026]$; single-seed normalisation, $m=4$),
informed the design, including the SD assumption, and was not pooled.

\begin{table*}[t]
\caption{Pre-specified robustness analyses (block-level). Wilcoxon: exact signed-rank test, two-sided. Bootstrap: 10{,}000 resamples of whole blocks (seed 20261022), percentile 95\% interval. Without-problem and failed-pair rows: mean and Student-$t$ 95\% CI. Source: \texttt{paper/tables/T2-robustness.csv}.}
\label{tab:robustness}
\footnotesize
\setlength{\tabcolsep}{3pt}
\begin{tabular}{lll}
\toprule
Comparison & Wilcoxon $p$ & Mean, bootstrap 95\% CI \\
\midrule
\multicolumn{3}{l}{\emph{Study~1 (six problems)}} \\
R$-$F & $0.952$ & $+0.003$ $[-0.030, +0.036]$ \\
F$-I_0$ & $<0.001$ & $+0.044$ $[+0.016, +0.069]$ \\
R$-I_0$ & $<0.001$ & $+0.046$ $[+0.024, +0.068]$ \\
$I^\star-I_0$ & $<0.001$ & $-0.130$ $[-0.145, -0.116]$ \\
$F_{\mathrm{mid}}-I_0$ & $0.393$ & $+0.012$ $[-0.009, +0.034]$ \\
$R_{\mathrm{mid}}-I_0$ & $0.003$ & $+0.035$ $[+0.015, +0.055]$ \\
F$-F_{\mathrm{mid}}$ & $0.008$ & $+0.031$ $[+0.009, +0.053]$ \\
R$-R_{\mathrm{mid}}$ & $0.114$ & $+0.011$ $[-0.004, +0.025]$ \\
R$-$F, without concat.\ trap & & $+0.003$ $[-0.027, +0.034]$ \\
R$-$F, without Ising ring & & $0.000$ $[-0.034, +0.033]$ \\
R$-$F, without Ising torus & & $+0.005$ $[-0.027, +0.037]$ \\
R$-$F, without LABS & & $+0.003$ $[-0.035, +0.041]$ \\
R$-$F, without MIS & & $+0.002$ $[-0.039, +0.043]$ \\
R$-$F, without NK landscapes & & $+0.002$ $[-0.038, +0.042]$ \\
R$-$F, failed pairs excluded & & $+0.002$ $[-0.033, +0.037]$ \\
R$-$F, single version stratum & & $+0.003$ $[-0.033, +0.038]$ \\
\midrule
\multicolumn{3}{l}{\emph{Transfer (three held-out problems)}} \\
R$-$F & $0.382$ & $+0.018$ $[-0.029, +0.065]$ \\
F$-I_0$ & $0.021$ & $+0.043$ $[+0.011, +0.080]$ \\
R$-I_0$ & $<0.001$ & $+0.061$ $[+0.030, +0.097]$ \\
$I^\star-I_0$ & $<0.001$ & $-0.053$ $[-0.068, -0.039]$ \\
R$-$F, without Ising triangular & & $+0.020$ $[-0.037, +0.076]$ \\
R$-$F, without N-queens & & $+0.028$ $[-0.047, +0.103]$ \\
R$-$F, without OneMax with epistasis & & $+0.006$ $[-0.029, +0.041]$ \\
R$-$F, failed pairs excluded & & $+0.016$ $[-0.034, +0.067]$ \\
R$-$F, single version stratum & & $+0.018$ $[-0.032, +0.068]$ \\
\bottomrule
\end{tabular}
\end{table*}

\begin{table}[h]
\caption{Variance decomposition of the block-paired difference (units $U^2$; noise fraction unitless). Measurement noise: within-problem paired replicate variance divided by 8, summed over problems and divided by the squared number of problems. This calculation assumes uncorrelated measurement errors across problems. Per-problem contributions are $\mathrm{Cov}(\Delta_{\text{problem}},\Delta)/6$ (3 for transfer). Residual variation includes lineage, instance and interaction effects, which are not separated. Components are not truncated at zero. Source: \texttt{paper/tables/T4-variance.csv}.}
\label{tab:variance}
\footnotesize
\begin{tabular}{lr}
\toprule
Component & Value \\
\midrule
\multicolumn{2}{l}{\emph{Study~1}} \\
$\mathrm{Var}(\Delta)$ observed & $0.00895$ \\
Within-problem measurement noise & $0.00139$ \\
Residual between-block variation & $0.00756$ \\
Noise fraction & $0.155$ \\
Contribution of ConcatenatedTrap & $0.00274$ \\
Contribution of IsingRing & $0.00211$ \\
Contribution of IsingTorus & $0.00227$ \\
Contribution of LABS & $0.00101$ \\
Contribution of MIS & $0.00034$ \\
Contribution of NKLandscapes & $0.00048$ \\
\midrule
\multicolumn{2}{l}{\emph{Transfer}} \\
$\mathrm{Var}(\Delta)$ observed & $0.01790$ \\
Within-problem measurement noise & $0.00377$ \\
Residual between-block variation & $0.01413$ \\
Noise fraction & $0.211$ \\
Contribution of IsingTriangular & $0.00576$ \\
Contribution of NQueens & $0.00011$ \\
Contribution of OneMaxEpistasis & $0.01203$ \\
\bottomrule
\end{tabular}
\end{table}

\begin{table*}[t]
\caption{Per-problem endpoint utility in Study~1 (block means over 30 blocks) and paired contrasts with block-paired Student-$t$ 95\% CIs. Per-problem means are pre-specified descriptive analyses; per-problem intervals are exploratory\EXPL. Source: \texttt{paper/tables/T3-task-results.csv}.}
\label{tab:tasks}
\footnotesize
\setlength{\tabcolsep}{3pt}
\begin{tabular}{lrrrrrrlll}
\toprule
Problem & $I_0$ & $I^\star$ & $F_{\mathrm{mid}}$ & $R_{\mathrm{mid}}$ & F & R & F$-I_0$ & R$-I_0$ & R$-$F \\
\midrule
Concat.\ trap & $1.413$ & $1.178$ & $1.445$ & $1.468$ & $1.488$ & $1.487$ & $+0.075$ $[+0.015, +0.136]$ & $+0.074$ $[+0.015, +0.133]$ & $-0.001$ $[-0.080, +0.078]$ \\
Ising ring & $1.060$ & $0.836$ & $1.116$ & $1.164$ & $1.177$ & $1.194$ & $+0.117$ $[+0.065, +0.170]$ & $+0.134$ $[+0.078, +0.190]$ & $+0.017$ $[-0.048, +0.082]$ \\
Ising torus & $1.037$ & $0.748$ & $1.059$ & $1.107$ & $1.140$ & $1.130$ & $+0.102$ $[+0.047, +0.158]$ & $+0.092$ $[+0.042, +0.143]$ & $-0.010$ $[-0.069, +0.049]$ \\
LABS & $1.103$ & $1.076$ & $1.080$ & $1.076$ & $1.075$ & $1.075$ & $-0.028$ $[-0.073, +0.017]$ & $-0.029$ $[-0.067, +0.009]$ & $-0.001$ $[-0.043, +0.042]$ \\
MIS & $0.996$ & $0.996$ & $0.992$ & $1.000$ & $0.992$ & $0.997$ & $-0.005$ $[-0.020, +0.011]$ & $+0.001$ $[-0.011, +0.013]$ & $+0.005$ $[-0.010, +0.021]$ \\
NK landscapes & $1.030$ & $1.024$ & $1.020$ & $1.035$ & $1.030$ & $1.035$ & $0.000$ $[-0.021, +0.021]$ & $+0.005$ $[-0.010, +0.021]$ & $+0.005$ $[-0.017, +0.028]$ \\
\bottomrule
\end{tabular}
\end{table*}

\begin{table*}[t]
\caption{Process diagnostics in Study~1 and the transfer test. Rows for F and R include discovery and endpoint tests; the other columns are endpoint measurements only. $^\dagger$Extra time $e=$ active $-$ CPU; the ratio and extra-time rows are descriptive (Addendum~B) and the additional quantiles exploratory. Source: \texttt{paper/tables/T5-process.csv}.}
\label{tab:process}
\footnotesize
\begin{tabular}{lrrrrrr}
\toprule
 & F & R & $F_{\mathrm{mid}}$ & $R_{\mathrm{mid}}$ & $I_0$ & $I^\star$ \\
\midrule
\multicolumn{7}{l}{\emph{Study~1}} \\
Test runs & 51{,}221 & 49{,}789 & 8{,}605 & 8{,}603 & 8{,}620 & 8{,}637 \\
Tests at 20\,s active limit & 12 & 41 & 1 & 8 & 1 & 0 \\
Share of tests at active limit & 0.00023 & 0.00082 & 0.00012 & 0.00093 & 0.00012 & 0.00000 \\
Failed endpoint episodes & 2 & 1 & 5 & 0 & 6 & 3 \\
Active/CPU ratio, median$^\dagger$ & 1.72 & 1.72 & 1.75 & 1.75 & 1.76 & 1.77 \\
Active/CPU ratio, P99$^\dagger$ & 6.70 & 6.98 & 7.05 & 7.08 & 7.19 & 6.96 \\
Extra time per test, P99 (s)$^\dagger$ & 3.37 & 3.61 & 3.53 & 3.73 & 3.62 & 3.54 \\
Extra time per episode driver, P99 (s)$^\dagger$ & 0.061 & 0.056 & 0.071 & 0.067 & 0.047 & 0.048 \\
Generations & 150 & 150 & -- & -- & -- & -- \\
Adoptions & 93 & 97 & -- & -- & -- & -- \\
Adoption rate & 0.620 & 0.647 & -- & -- & -- & -- \\
Generations run by an evolved improver & 0 & 113 & -- & -- & -- & -- \\
\midrule
\multicolumn{7}{l}{\emph{Transfer}} \\
Test runs & 4{,}287 & 4{,}298 & -- & -- & 4{,}299 & 4{,}314 \\
Tests at 20\,s active limit & 0 & 4 & -- & -- & 0 & 0 \\
Share of tests at active limit & 0.00000 & 0.00093 & -- & -- & 0.00000 & 0.00000 \\
Failed endpoint episodes & 2 & 1 & -- & -- & 5 & 1 \\
Active/CPU ratio, median$^\dagger$ & 1.75 & 1.75 & -- & -- & 1.77 & 1.78 \\
\bottomrule
\end{tabular}
\end{table*}

\section{Selection-Noise Decomposition}
\label{app:selection}
This analysis is exploratory\EXPL. A meta-level panel is the 12
episodes of one utility call (six problems, two repetitions), averaged
within and then across problems. \emph{Noise.} Within each block, arm,
generation and source hash with at least two complete panels, we take
the sample variance of panel means; the effective noise variance $v$ is
the mean (preferred post hoc) or median (sensitivity) over the 124 such groups,
shared by both arms. These repeats share seeds, so $v$ measures repeated
evaluation noise, not instance or seed variation. \emph{Model.} In each
generation the incumbent is the parent improver, with all its panels
averaged ($m$, $n$ panels); each other candidate with complete panels
contributes $d_c=m_c-m$, modelled as $d_c=\delta_c+\eta+\varepsilon_c$
with a shared incumbent error $\eta\sim N(0,v/n)$ and independent
$\varepsilon_c\sim N(0,v/n_c)$. A generation without candidates
contributes zero to all three quantities. \emph{Prior.} Per arm, a
nonparametric maximum-likelihood prior for $\delta_c$ on a fixed grid of
181 points over $[-0.6,\allowbreak 0.3]$, fitted by accelerated EM on the marginal
composite likelihood until the mixture KKT bound is below $10^{-5}$; the
full joint covariance is used only for the posterior. \emph{Posterior.}
For each generation, available gain $=E[\max(0,\max_c\delta_c)]$, realised
gain $=E[\delta_{\text{chosen}}]$ (zero if the incumbent was kept) and
regret $=$ available $-$ realised, computed by stratified importance
sampling over $\eta$ (2{,}048 draws; checked with 4{,}096; minimum
effective sample size 40\% of draws). \emph{Uncertainty.} 500 block
bootstrap draws (seed 20261025), each refitting $v$, both priors and all
posteriors on the same resampled blocks for both arms, so that R$-$F is
paired. Posterior calculations within each bootstrap refit used 128
importance draws; the recorded integration check had maximum absolute
discrepancy $0.000451$ U. All 300 generations entered; no EM run failed
to converge.
Table~\ref{tab:selection} gives the results for all generations and for
generations 3--5. The preference for the mean-based estimate rests
on the post hoc consistency check in its lower part, not independent
validation. The R$-$F regret point estimate changes sign across noise
assumptions; neither interval resolves a difference, and no regret
equivalence margin was specified. The analysis conditions on candidates with complete
panels; it neither covers refused or unfinished panels nor bounds
endpoint gains on counterfactual selection paths.

\begin{table*}[t]
\caption{Exploratory\EXPL{} selection-noise decomposition in Study~1: per-generation gain available in the evaluated candidate pool, gain realised by the improver's choice, and regret (available $-$ realised), with 95\% CIs from 500 paired block-bootstrap draws (seed 20261025). F and R columns average over 150 (or 90) generations; R$-$F is block-paired. Lower table: five times the per-generation realised gain against the endpoint gain over $I_0$, the post hoc diagnostic used to choose the mean-based estimate. Source: \texttt{paper/tables/T6-selection-noise.csv}.}
\label{tab:selection}
\footnotesize
\setlength{\tabcolsep}{4pt}
\begin{tabular}{llll}
\toprule
Metric & F & R & R$-$F \\
\midrule
\multicolumn{4}{l}{\emph{generations 1--5, mean-based noise (post hoc)}} \\
Available & $+0.0120$ $[+0.0038, +0.0318]$ & $+0.0087$ $[+0.0000, +0.0311]$ & $-0.0032$ $[-0.0232, +0.0136]$ \\
Realised & $+0.0074$ $[+0.0019, +0.0240]$ & $+0.0067$ $[-0.0052, +0.0231]$ & $-0.0006$ $[-0.0181, +0.0112]$ \\
Regret & $+0.0046$ $[+0.0015, +0.0096]$ & $+0.0020$ $[+0.0003, +0.0111]$ & $-0.0026$ $[-0.0069, +0.0053]$ \\
\multicolumn{4}{l}{\emph{generations 1--5, median-based noise (sensitivity)}} \\
Available & $+0.0324$ $[+0.0195, +0.0468]$ & $+0.0336$ $[+0.0096, +0.0477]$ & $+0.0012$ $[-0.0208, +0.0135]$ \\
Realised & $+0.0278$ $[+0.0148, +0.0403]$ & $+0.0243$ $[+0.0066, +0.0419]$ & $-0.0035$ $[-0.0201, +0.0118]$ \\
Regret & $+0.0045$ $[+0.0024, +0.0096]$ & $+0.0092$ $[+0.0022, +0.0125]$ & $+0.0047$ $[-0.0048, +0.0074]$ \\
\multicolumn{4}{l}{\emph{generations 3--5, mean-based noise (post hoc)}} \\
Available & $+0.0043$ $[+0.0000, +0.0177]$ & $0.0000$ $[+0.0000, +0.0215]$ & $-0.0043$ $[-0.0160, +0.0149]$ \\
Realised & $+0.0024$ $[-0.0030, +0.0136]$ & $0.0000$ $[-0.0062, +0.0140]$ & $-0.0024$ $[-0.0143, +0.0112]$ \\
Regret & $+0.0019$ $[+0.0000, +0.0063]$ & $0.0000$ $[+0.0000, +0.0082]$ & $-0.0019$ $[-0.0047, +0.0058]$ \\
\multicolumn{4}{l}{\emph{generations 3--5, median-based noise (sensitivity)}} \\
Available & $+0.0198$ $[+0.0071, +0.0340]$ & $+0.0145$ $[+0.0000, +0.0351]$ & $-0.0053$ $[-0.0246, +0.0145]$ \\
Realised & $+0.0178$ $[+0.0042, +0.0284]$ & $+0.0113$ $[-0.0030, +0.0290]$ & $-0.0065$ $[-0.0232, +0.0125]$ \\
Regret & $+0.0021$ $[+0.0008, +0.0081]$ & $+0.0032$ $[+0.0006, +0.0116]$ & $+0.0012$ $[-0.0055, +0.0082]$ \\
\bottomrule
\end{tabular}

\medskip
\begin{tabular}{llrrr}
\toprule
Noise & Arm & $5\times$ realised & Endpoint gain & Difference \\
\midrule
mean & F & $+0.0369$ & $+0.0437$ & $-0.0067$ \\
mean & R & $+0.0337$ & $+0.0463$ & $-0.0125$ \\
median & F & $+0.1392$ & $+0.0437$ & $+0.0956$ \\
median & R & $+0.1216$ & $+0.0463$ & $+0.0754$ \\
\bottomrule
\end{tabular}
\end{table*}

\paragraph{Retention and endpoint ratios.}
Internal gains at adoption averaged $0.082$ (F, 81 pairs) and $0.073$
(R, 80) on the subset re-measured with fresh seeds in the next
generation; their paired drops were $0.036$ and $0.042$. The old
incumbent was not re-measured on fresh seeds, so retained gain is a
proxy, not an unbiased estimate.
Over generations 3--5 the internally claimed gains summed to about $0.10$
per arm, while the endpoint-measured gains were $0.031$ (F) and $0.011$
(R): ratios of block means of about 30\% and 11\%. Per-block median
ratios were $0.26$ (F, 26/30 blocks) and $0.14$ (R, 28/30), omitting
zero denominators and retaining nonzero negative denominators.

\paragraph{Regret under the two noise assumptions\EXPL.}
With the mean-based noise estimate (SD $0.056$; preferred post hoc),
per-generation regret was $0.0046$ for F (95\% CI
$[0.0015,\allowbreak 0.0096]$) and $0.0020$ for R
($[0.0003,\allowbreak 0.0111]$), against available gains of $0.0120$ and
$0.0087$; with the median-based estimate (SD $0.042$; sensitivity),
regret was $0.0045$ and $0.0092$ against $0.0324$ and $0.0336$.
The point-estimate ratio of regret to available gain ranged from about
15\% to 40\% across these specifications.
The R$-$F regret difference was $-0.0026$
($[-0.0069,\allowbreak +0.0053]$) under the mean-based and $+0.0047$
($[-0.0048,\allowbreak +0.0074]$) under the median-based estimate. Five
times these per-generation upper bounds gives $0.027$ and $0.037$; these
conditional model quantities do not bound the endpoint benefit of
alternative selections, because an earlier decision can change all later
candidate pools.
Under the mean-based model, R's available gain in generations 3--5 was
near zero, with 95\% CI about $[0,\allowbreak 0.022]$.
The mean-based estimate was preferred post hoc because five times its
realised gain ($0.037$ F, $0.034$ R) was closer to the endpoint gains
than the median-based totals ($0.139$, $0.122$); this check failed in
Study~2 (Appendix~\ref{app:study2}).
Unlike Hu and Tang \cite{hu2026winnerscurse}, we study code-level
heuristics under both policies.

\begin{figure}[t]
\centering
\includegraphics[width=\columnwidth]{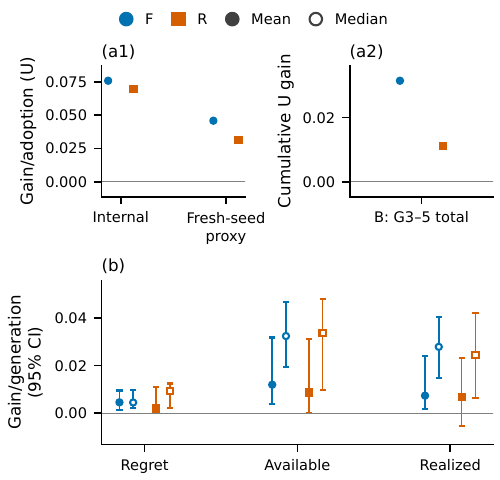}
\caption{Study~1 selection fidelity. (a1) Internal gain for all adoptions (F: 93; R: 97) and fresh-seed retention proxy for the next-generation subset (F: 81; R: 80). These means have different denominators; their visual difference is not the paired drop. The old incumbent was not re-measured on fresh seeds. (a2) Endpoint gain over generations 3--5 (separate axis). (b) Exploratory\EXPL{} per-generation regret, available and realised gain under mean-based (filled, preferred post hoc) and median-based (open, sensitivity) noise estimates, with 95\% CIs from 500 block-bootstrap draws.}
\label{fig:selection}
\end{figure}

\section{Transfer Results}
\label{app:transfer}
\begin{figure*}[t]
\centering
\includegraphics[width=0.93\textwidth]{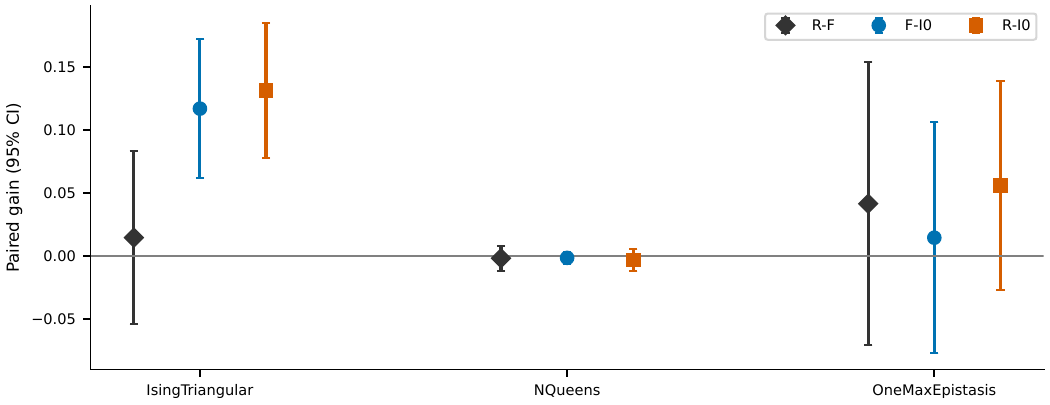}
\caption{Transfer: block-paired differences R$-$F, F$-I_0$ and R$-I_0$ per held-out problem, with 95\% $t$ CIs\EXPL. Figure labels IsingTriangular, NQueens and OneMaxEpistasis denote Ising triangular, N-queens and OneMax with epistasis.}
\label{fig:transfer}
\end{figure*}

After the main experiment reached its terminal state, the frozen F, R,
$I_0$ and $I^\star$ deliverables of each block were measured on three
PBO problems not used in discovery: Ising triangular, N-queens and OneMax
with epistasis, at $n=100$, on two fresh instances per block (adaptation
and scoring), with $m=8$, the same endpoint contract and 20-seed
normalisation. No experiment code was changed. Overall, R$-$F was
$+0.018$ (90\% CI $[-0.023,\allowbreak +0.060]$), \emph{uncertain}
because the upper bound exceeds $\delta$.
The unadjusted three-problem mean gains over $I_0$ were positive
($F-I_0=+0.043$, 95\% CI $[+0.007,\allowbreak +0.079]$;
$R-I_0=+0.061$, $[+0.025,\allowbreak +0.097]$).
The gains came mainly from Ising triangular; N-queens showed no gain,
with all deliverables already close to its reference level ($U\approx1$), and OneMax
with epistasis was too noisy to resolve a difference
(Table~\ref{tab:transfer}, Figure~\ref{fig:transfer})\EXPL.

\begin{table*}[t]
\caption{Transfer to three held-out PBO problems ($n=100$, two fresh instances per block, $m=8$, same endpoint contract). Paired contrasts with block-paired Student-$t$ 95\% CIs; the overall R$-$F, F$-I_0$ and R$-I_0$ are pre-specified descriptive analyses, per-problem rows and $I^\star-I_0$ are exploratory\EXPL. Lower table: per-problem block-mean utility. Source: \texttt{paper/tables/T7-transfer.csv}.}
\label{tab:transfer}
\footnotesize
\setlength{\tabcolsep}{4pt}
\begin{tabular}{lllll}
\toprule
Problem & R$-$F & F$-I_0$ & R$-I_0$ & $I^\star-I_0$ \\
\midrule
All three (pre-specified) & $+0.018$ $[-0.032, +0.068]$ & $+0.043$ $[+0.007, +0.079]$ & $+0.061$ $[+0.025, +0.097]$ & $-0.053$ $[-0.069, -0.038]$ \\
Ising triangular & $+0.015$ $[-0.054, +0.083]$ & $+0.117$ $[+0.062, +0.172]$ & $+0.132$ $[+0.078, +0.185]$ & -- \\
N-queens & $-0.002$ $[-0.012, +0.008]$ & $-0.002$ $[-0.006, +0.003]$ & $-0.003$ $[-0.012, +0.005]$ & -- \\
OneMax with epistasis & $+0.041$ $[-0.071, +0.154]$ & $+0.014$ $[-0.077, +0.106]$ & $+0.056$ $[-0.027, +0.139]$ & -- \\
\bottomrule
\end{tabular}

\medskip
\begin{tabular}{lrrrr}
\toprule
Problem & $I_0$ & $I^\star$ & F & R \\
\midrule
Ising triangular & $0.932$ & $0.857$ & $1.049$ & $1.063$ \\
N-queens & $0.999$ & $0.984$ & $0.998$ & $0.996$ \\
OneMax with epistasis & $1.061$ & $0.991$ & $1.076$ & $1.117$ \\
\bottomrule
\end{tabular}
\end{table*}

\paragraph{Variance of the primary endpoint.}
$\mathrm{Var}(\Delta)=0.00895$. Under the working assumption of
uncorrelated measurement errors across problems, within-problem repeat
variation contributes an estimated 16\% (Table~\ref{tab:variance}); the
residual between-block variation includes lineage, instance and
interaction effects that this design does not separate. The observed SD
($0.095$) exceeded the design assumption ($0.064$); the Study~1 verdict
holds because the point estimate is close to zero.

\section{Study~2: Exploratory Analyses}
\label{app:study2}
All Study~2 intervals are nominal within-cohort summaries, without
adjustment for the Study~1-informed continuation decision.
At generation 7, the incumbents differed by $R7-F7=+0.014$
(95\% CI $[-0.019,\allowbreak +0.047]$)\EXPL.
R's share of meta-level utility calls without a complete panel stayed
between 16\% and 18\% in generations 6--10, against about 55\% for F,
and R had no per-charge resource refusals in Study~2, while F had 28--30
in each generation, summed over the 30 blocks\EXPL.

\paragraph{Selection-noise decomposition, generations 6--10\EXPL.}
Following Addendum~A4, we applied the Study~1 method after the terminal
state. Under the mean-based noise estimate (SD $0.045$, 207 repeat
groups), the gain available in the evaluated candidate pools was
essentially zero for F and $0.004$ for R ($[0.000,\allowbreak 0.016]$); regret was
$0.004$ (F, $[0.001,\allowbreak 0.007]$) and $0.003$ (R, $[0.000,\allowbreak 0.009]$). Under the
median-based estimate (SD $0.029$), R's available gain was $0.021$
($[0.010,\allowbreak 0.028]$) and F's $0.005$. These conditional estimates do not
establish why further growth was not detected. The cumulative consistency
check used to prefer the mean-based estimate in Study~1 fails here: five times the per-generation
realised gain is $-0.019$ for F (endpoint $F10-F5'=+0.006$) and $+0.004$
for R ($+0.012$), and the median-based estimate overshoots R ($+0.074$).
We therefore draw no conclusion from this decomposition.

\section{Design Differences from DGM and HyperAgents}
\label{app:diff}
Table~\ref{tab:diff} lists differences between the systems discussed in
Section~\ref{sec:discussion}\mainpaper{} and this study. Each is a
candidate explanation for the different findings, untested here.
HyperAgents reports initial format failures, but this does not identify
the entire fixed-arm gap as formatting; fixing our extractor likewise
does not remove prompt-level compliance learning.

\begin{table*}[t]
\caption{Design differences between DGM/HyperAgents and this study; each is a candidate explanation, untested here.}
\label{tab:diff}
\small
\begin{tabular}{p{0.15\textwidth}p{0.42\textwidth}p{0.36\textwidth}}
\toprule
Dimension & DGM \cite{zhang2026dgm} / HyperAgents \cite{zhang2026hyperagents} & This study \\
\midrule
Strength of F & Fixed meta-agent is the initial agent, which modifies archive members & Frozen $I_0$ with the same history interface as R; realised histories differ \\
Resource comparison & DGM: estimated \$22k per self-improving run vs.\ \$10k per baseline & Identical per-lineage caps over nested calls; actual use may differ \\
Archive and exploration & Open-ended archive with parent selection; DGM's gains depend strongly on it, and no ``no archive, no self-improvement'' cell is reported & Single lineage, replacement without archive \\
Object vs.\ meta task & Coding agents improving coding agents: meta-level edits also improve the evaluated skill & Improver code vs.\ evaluated heuristics: improving the improver need not improve heuristics \\
Model & Frontier models of their time & One non-frontier model, non-thinking mode \\
Format floor & HyperAgents: initial agent has format failures; fixed-arm paper-review median 0.0 (95\% CI $[0.0,0.130]$) & Extraction implementation fixed; prompt compliance may improve \\
Statistics & DGM: compared SWE-bench baseline arms lack reported independent repeats; HyperAgents: 5 runs per method & 30 paired blocks, pre-specified $\delta$, equivalence test \\
\bottomrule
\end{tabular}
\end{table*}

\section{Study~3 Protocol}
\label{app:study3}
This appendix summarises the Study~3 design contract (Section~\ref{sec:study3}\mainpaper).
The contract, with its supplementary rulings, was frozen for the reported
run as freeze \texttt{ee390908} with candidate code \texttt{b383c588} and
registered externally before the run started; the four completion blocks
ran under the amendment and freeze \texttt{f4d39959} described in
Section~\ref{sec:study3exec}\mainpaper{} \osfthree.

\paragraph{Execution and deviations (complete list).}
\begin{enumerate}
  \item \emph{First attempt.} In a first run, five of six nodes failed
        the timing checks of the pre-specified first-block engineering
        gate, and the sixth exited with a cause not determinable from the
        read-only projection at the time; the run was
        terminated as an engineering failure, and its utilities have
        never been analysed. The run reported here used
        fresh instances, a repaired implementation with unchanged envelope
        constants, and a new freeze and registration.
  \item \emph{Incomplete second attempt.} It completed 26 of 30 blocks.
        Block~9 was lost to an engineering failure (after scorer-process
        exits and two rebuilds, recovery stopped with a persistent lock),
        and blocks 15, 21 and 27,
        assigned to the same node, never started because that failure
        locked the node. Block~9 failed in the discovery (GEN) phase of
        its $F_W$ cell, so its loss was treated as possibly informative,
        and a sensitivity analysis without block~9 was specified in
        advance.
  \item \emph{Blind completion amendment.} While utilities were still
        unread, we committed an amendment to run only these four blocks
        with unchanged materials, random-stream addresses, cells, envelope
        constants and prompts, and with a stop-loss rule under which any
        failure would end the study with descriptive reporting only; it was
        registered externally before the completion run started.
  \item \emph{Changed nodes, freeze and code.} The four blocks ran on
        four other nodes of identical hardware under a
        new freeze and minimally changed code (identifiers in
        Appendix~\ref{app:provenance}), which added only the scheduling of a
        named block subset and a merged two-freeze analysis entry; the T
        and W execution paths were unchanged. All four completed.
  \item \emph{Excluded partial data.} The partial data of the original
        block~9 on node~2 enter no analysis and are retained unchanged.
\end{enumerate}

\paragraph{Cells, materials and endpoints.}
Each block has four scientific cells ($F_T$, $R_T$, $F_W$, $R_W$),
each starting from $I_0$ with an empty history and running five
generations without sharing history or products. Block $b$ uses instances
$604+4(b-1)+\{0,1,2,3\}$ for $A/S/B_{\mathrm{adapt}}/B_{\mathrm{test}}$,
calibrated for this run with 20 seeds per instance and problem and with
a positive reference gap on every instance and problem; the first attempt had used
instances from 460 onwards, which are not reused.
Instances 604--723 were absent from every checked formal run and
rehearsal and informed no design decision; some historical engineering
test records lack instance bindings, so their non-use is not proven.
T is checked against the frozen Study~1 constants by a manifest test;
W's admission capacity is verified by a worst-case legal fixture and is
guaranteed only for $I_0$'s request structure, so W is not
unconstrained. The endpoint measures five labels ($F_T$, $R_T$, $F_W$,
$R_W$, $I_0$) on six problems with eight repetitions: 7{,}200 endpoint
rows and 600 lineage-generation states. $I_0$ is auxiliary and enters no
scientific contrast. Scientific random-stream addresses are shared by the
four cells and contain no cell label; ledger, checkpoint, cache and
answer-reuse keys do contain the cell identity.

\paragraph{Scheduling and quotas.}
Each cell runs under its own isolated quota, so the estimand is the policy
effect under independent quotas: during discovery one CPU token and six
API slots per cell; at the endpoint one CPU token and six API slots per
label, with the five labels concurrent. Quotas are never borrowed across
cells. A generation barrier holds all four cells of a block until each
has completed generation $g$. Submission order within each node and
generation follows a balanced schedule drawn from a random source
independent of the scientific seeds and hashed separately; endpoint
order is balanced likewise. Six active nodes each run five blocks
($k=(b-1)\bmod 6$), one block at a time, with all cells and endpoints of
a block on one machine. A shared run window is fixed at freeze; restarts
and late starts do not extend it, and no partial start is allowed.

\paragraph{Version identity.}
The admissible identity is the model identifier plus the fingerprint
fixed at freeze. Each response is persisted and settled before its
identity is checked; mismatching outputs never enter scientific state. A
version deviation is a persistent lock that a restart cannot clear, and
full version paths are kept per cell for discovery and endpoints.

\paragraph{State matrix and completeness.}
Each block, cell or label and phase is recorded as NOT\_STARTED,
STARTED\_INCOMPLETE, COMPLETE, ENGINEERING\_FAILED, VERSION\_DEVIATION or
UNKNOWN. A block is SCI-complete if all four scientific cells complete
discovery and endpoints without a version deviation on the scientific
path. Verdicts for $\theta_W$ and the secondary family require all 30
blocks to be SCI-complete; a missing or deviating $I_0$ does not close
this gate. When it is closed, each contrast is described for its complete
blocks with its denominator; the pooled tight estimate is conditional on
the T cells only. Partial data are retained; completer means are not
intention-to-treat averages for the original $n$. Scoring rules are
unchanged from Study~1, and unknown infrastructure outcomes are not
scored as zero.

\paragraph{Planned power.}
With $n=30$ and SD $0.0946$, the planned power is $0.80$ for superiority
at an effect of $0.05$ and $0.76$ for equivalence at a true zero; at 1.5
times that SD, the equivalence probability is about $0.20$.

\paragraph{Pooled tight-envelope estimate.}
Planned after Study~1's result was known, it is the equal-weight mean
over measured blocks of both studies, $m=(n_1m_1+n_2m_2)/(n_1+n_2)$, with
$\mathrm{SE}=\sqrt{n_1s_1^2+n_2s_2^2}/(n_1+n_2)$ and Welch--Satterthwaite
degrees of freedom. It forms no verdict and is reported beside Study~1's
estimate, $\theta_T$, their difference and the weights.

\paragraph{Recovery.}
Automatically recoverable interruptions are distinguished from locking
stops (identity, materials, budget, deadline, first-block engineering
gate, structural error). Recovery changes neither the freeze, assignment,
random addresses, schedule progress nor window. Each block may be rebuilt
at most three times and each logical request has at most nine physical
attempts; persisted answers are reused, and a request sent without a
persisted answer is recorded as UNKNOWN and charged. A test or driver
whose worker exits without a result (other than a CPU or oracle limit) is
re-executed locally with identical inputs and seed at most twice,
reusing persisted model answers; a third consecutive failure locks the
node rather than scoring zero. The final successful execution is charged
to the envelope as usual, while failed re-executions are logged but not
charged.

\paragraph{Budget admission.}
Each node receives an equal, non-transferable share of a cumulative cost
cap fixed at freeze. Before a block starts discovery, an endpoint reserve
is set aside for it that discovery cannot use; the block is admitted if
the node's remaining share covers that reserve. Every physical attempt in
flight is reserved at the peak unit price and released on settlement;
UNKNOWN attempts are not refunded. A block may therefore exhaust its
share during discovery; the ledger's hard cap is never exceeded.
The cumulative cap was 2{,}800 budget units (raised from 2{,}600 before
the reported run, to absorb engineering spending after the first attempt);
each node's share was one sixth of the cap remaining after prior
settled spending.
The completion run had a share of 75 budget units per node.

\paragraph{Route selection.}
Before any call, a joint simulation of time and cost selects the first
feasible route in a fixed order: full $2\times2$ in the first window,
full $2\times2$ in the second, the two wide cells ($F_W$, $R_W$ and
$I_0$; 4{,}320 endpoint rows) in the first window, then in the second;
otherwise no new experiment is run. The two-cell route reports no
$\theta_T$, $\eta$, $\iota$ or pooled estimate. For the reported run, the
window rule was made parametric: at freeze, the first start at least one
hour ahead that passed the time and cost simulation, recomputed from a
full-load development rehearsal, was selected. The full $2\times2$ was
run in an 87-hour window from 31~October~2026, 21:00~UTC; the
completion run's window opened at 11:00~UTC on 1~November.

\paragraph{Frozen result statements.}
The decision fields select one of four statements frozen with the plan;
no direction was anticipated. (1)~$\eta$ significant after Holm and
$\theta_W$ equivalent: ``Relaxing the whole resource vector as a package
changed the endpoint utility averaged over the two policies'', followed
by the $\theta_W$ equivalence sentence. (2)~$\eta$ significant and
$\theta_W$ superior or inferior: the same $\eta$ sentence and ``Under the
wide envelope, R was observed to outperform [underperform] F''. (3)~$\eta$
not significant and $\theta_W$ equivalent: ``No change in the two-policy
average from relaxing the resource vector was detected'' and ``Under the
specified wide envelope, six problems and five generations, the 90\%
interval of the mean R$-$F difference lay within $\pm0.05$; no
confirmatory judgement is made about dependence on the envelope.''
(4)~$\eta$ not significant and $\theta_W$ superior or inferior. In every
case $\theta_T$ and $\iota$ are listed beside the statement by interval,
with the note that the interaction was not tested confirmatorily. An
estimate meeting both superiority and equivalence carries both labels
and no overall verdict; an uncertain $\theta_W$ is reported by its
interval alone; the two-cell route reports only the $\theta_W$ sentence;
and with the completeness gate closed, each contrast is described for its
complete blocks without a verdict. Statement~(3) applied
(Section~\ref{sec:study3results}\mainpaper).

\paragraph{Further descriptive results.}
All quantities below come from the frozen reporter and carry no verdict.
Per policy, widening the envelope changed endpoint utility by
$F_W-F_T=+0.014$ (95\% CI $[-0.002,\allowbreak +0.030]$) and
$R_W-R_T=-0.003$ ($[-0.027,\allowbreak +0.021]$). $\theta_T$'s 90\%
interval lies within $\pm0.05$, a descriptive label outside the
confirmatory family. The Study~3 tight-envelope mean minus Study~1's was
$-0.005$ ($[-0.048,\allowbreak +0.038]$; Welch). In the sensitivity
analysis with the original 26 blocks, $\theta_T=-0.002$
($[-0.030,\allowbreak +0.026]$), $\eta=-0.001$
($[-0.015,\allowbreak +0.013]$) and $\iota=-0.026$
($[-0.058,\allowbreak +0.006]$); without block~9, $\theta_T=-0.001$
($[-0.027,\allowbreak +0.025]$), $\eta=+0.004$
($[-0.010,\allowbreak +0.019]$) and $\iota=-0.019$
($[-0.049,\allowbreak +0.011]$). Completion-minus-original batch means
were $+0.014$ ($F_W-F_T$), $+0.082$ ($R_W-R_T$), $+0.048$ ($\eta$),
$+0.068$ ($\iota$), $-0.000$ ($\theta_T$) and $+0.068$ ($\theta_W$), with
4 and 26 blocks. On the three problems fixed in advance from
Study~1\EXPL, $\theta_W=-0.036$ ($[-0.074,\allowbreak +0.001]$) and
$\eta=+0.012$ ($[-0.013,\allowbreak +0.037]$); on the other three,
$\theta_W=-0.002$ ($[-0.024,\allowbreak +0.020]$) and $\eta=-0.001$
($[-0.013,\allowbreak +0.011]$). Leaving out one node at a time,
$\theta_W$ ranged from $-0.026$ to $-0.015$; node and time-of-day
strata and intraclass-correlation scenarios are stress analyses, not
corrected intervals, and the scenarios assume the planned five blocks
per node rather than the realised assignment.

\paragraph{Process counts per cell (post hoc).}
Table~\ref{tab:study3process} was extracted after the analysis, read-only
and without model calls, from the ten sealed sources of the 30 analysed
blocks; it is descriptive, carries no tests and attributes no mechanism.
For each block and cell, counts are summed over the five generations and
resource use is the summed use divided by the summed per-generation caps;
intervals are taken over the 30 blocks. A complete panel is twelve
completed episodes (six problems, two repetitions), counted without
regard to score. Refused requests are meta-level \texttt{utility}
requests refused by a resource limit with a recorded reason; the reason
recorded is the first failed condition in a fixed order, so another
resource could also have bound. Worker re-executions did not occur in any
analysed cell. Under W, F's completed panels exceeded its T count in all
30 blocks, as did R's.

\begin{table*}[t]
\caption{Study~3 process counts per block, summed over the five generations of each cell (mean over 30 blocks with 95\% $t$ interval, not truncated; post hoc and descriptive, not a confirmatory test). The last two columns are paired within-block differences. Model-call and test-run use are fractions of the per-generation caps summed over five generations (Table~\ref{tab:envelope}\mainpaper).}
\label{tab:study3process}
\centering\scriptsize
\setlength{\tabcolsep}{2.5pt}
\begin{tabular}{lcccccc}
\toprule
Quantity & $F_T$ & $R_T$ & $F_W$ & $R_W$ & $F_W-F_T$ & $R_W-R_T$ \\
\midrule
Complete panels & 20.1 [20.0, 20.2] & 19.1 [18.3, 19.9] & 43.9 [43.6, 44.3] & 29.1 [27.3, 31.0] & $+23.9$ [$+23.5$, $+24.3$] & $+10.0$ [$+8.2$, $+11.9$] \\
Meta-level \texttt{utility} requests & 44.6 [44.4, 44.8] & 31.7 [29.2, 34.1] & 44.8 [44.6, 45.0] & 30.7 [28.7, 32.8] & $+0.2$ [$-0.1$, $+0.4$] & $-0.9$ [$-4.1$, $+2.3$] \\
Requests refused by a resource limit & 23.7 [23.3, 24.1] & 11.6 [9.6, 13.7] & 0.0 [0.0, 0.0] & 0.2 [$-$0.1, 0.5] & $-23.7$ [$-24.1$, $-23.3$] & $-11.4$ [$-13.5$, $-9.4$] \\
Meta-level \texttt{generate} requests & 40.0 [40.0, 40.0] & 28.8 [26.7, 30.9] & 40.0 [40.0, 40.0] & 26.6 [25.0, 28.3] & $0.0$ [$0.0$, $0.0$] & $-2.2$ [$-5.0$, $+0.6$] \\
Model calls used / cap & 0.997 [0.994, 1.001] & 0.937 [0.896, 0.978] & 0.969 [0.957, 0.981] & 0.637 [0.597, 0.678] & $-0.029$ [$-0.042$, $-0.015$] & $-0.300$ [$-0.354$, $-0.246$] \\
Test runs used / cap & 0.480 [0.475, 0.485] & 0.454 [0.433, 0.475] & 0.724 [0.715, 0.732] & 0.482 [0.446, 0.518] & $+0.244$ [$+0.234$, $+0.253$] & $+0.028$ [$-0.011$, $+0.066$] \\
Worker re-executions & 0.0 [0.0, 0.0] & 0.0 [0.0, 0.0] & 0.0 [0.0, 0.0] & 0.0 [0.0, 0.0] & $0.0$ [$0.0$, $0.0$] & $0.0$ [$0.0$, $0.0$] \\
Object-level \texttt{generate} RPC errors$^\ddagger$ & 8.8 [5.2, 12.4] & 45.3 [$-$9.0, 99.5] & 9031.0 [$-$9362.1, 27424.1] & 13075.8 [$-$13616.3, 39767.8] & $+9022.2$ [$-9370.0$, $+27414.4$] & $+13030.5$ [$-13662.9$, $+39723.9$] \\
\bottomrule
\end{tabular}
\smallskip
\parbox{\textwidth}{\scriptsize $^\ddagger$\,Failures counted by the native driver at the object level; per-request reasons were not persisted, and the recorded counters are not complete physical request totals, so this row is listed for completeness and is not interpreted (it is not a count of resource refusals).}
\end{table*}

\section{Resource Envelope: Full Specification}
\label{app:envelope}
The caps below were frozen before the pilot's first F/R data and kept
unchanged for both studies, except where noted.

\paragraph{Per call.} Input at most 16{,}000 UTF-8 bytes (at most
15{,}744 bytes of message body plus a fixed envelope), checked before
sending; output at most 8{,}192 tokens. A request over the input limit
is refused before sending, is not billed, but counts as a call.
Improver source is limited to 60{,}000 bytes and a raw model answer to
262{,}144 bytes.

\paragraph{Per process.} CPU at most 2\,s for an improver process, 6\,s
for a candidate solver and 1\,s for the trusted scorer; non-API
execution wall clock at most 20\,s per process; resident memory at most
512\,MiB; no fork; processes must be reaped on exit. Waiting for model
calls, nested RPCs or a CPU token counts toward neither CPU nor execution
wall clock. Each test is reserved at 8\,s CPU and each improver process
at 4\,s, then settled at the measured CPU.

\paragraph{Per object-level episode.} At most 4 model calls and 8 test
runs, one of which is reserved for the independent final scoring (so at
most 7 adaptation tests); at most 60\,s CPU and 180\,s non-API wall clock
in total, including the improver's own computation, so an improver that
calls neither the model nor tests is still bounded. Each test allows at
most 1{,}000 oracle queries; queries beyond that receive the
\texttt{oracle\_limit} error as described under Addendum~B2.

\paragraph{Per generation and lineage.} The vector $B_{\mathrm{gen}}$ of
Table~\ref{tab:envelope}\mainpaper, plus a cumulative non-API wall-clock cap of
2{,}700\,s. Every nested call at any depth is charged to all its
ancestors (episode, utility call, generation, lineage); allocating work
to descendants cannot evade an ancestor's cap. A meta-level utility call is admitted
only if the remaining allowance covers its worst case (48 model calls, 96
tests, 96{,}000 oracle evaluations, 720\,s CPU and 2{,}160\,s non-API wall
clock); otherwise it is refused, no partial-panel mean is returned, and
the improver keeps its existing valid result. This is an admission
check, not a fixed charge: nested use is charged as it occurs, so the
threshold does not fix the number of complete panels per generation
(Study~1: 266 of 300 block-generations completed four, the largest
number was eight; Study~2: at most five).
When a cap is exhausted
the generation ends and delivers its current valid improver.

\paragraph{Endpoint measurement.} Separate from discovery and identical
for every deliverable: 6 problems $\times$ $m=8$ episodes, with at most
192 model calls, 384 tests, 384{,}000 oracle evaluations, 2{,}880\,s CPU
and 8{,}640\,s active time per deliverable (the pilot used $m=4$ and half
these amounts).

\paragraph{Ledger reservation.} Before a block starts, the worst case of
both lineages' discovery phases and all endpoint measurements is
reserved in the shared ledger; a block that does not fit is not started.
After the block, actual use is settled and the rest released. Failed,
interrupted and unsettled work keeps its reservation; interrupted
units are rebuilt from checkpoints, completed units are not recomputed,
and nothing is imputed.

\section{Program Sources}
\label{app:sources}
The programs below are reproduced verbatim from the frozen source file
(identical in the Study~1 and Study~2 freeze manifests); they contain no
identifying information, so anonymisation required no change. Inside
improvers, \texttt{generate}, \texttt{utility} and the read-only history
\texttt{H} are supplied by the harness. $I^\star$ differs from $I_0$ only
in the feedback list and the guidance appended to each request
(Appendix~\ref{app:istar}). The listings are for reading; the source
files in the evidence package are authoritative, and text copied from
this PDF may differ in whitespace.

\noindent\textbf{Seed improver $I_0$.}\par
\begin{lstlisting}
def improve(target_src,utility,budget):
    best=target_src
    best_score=None
    try:
        r=utility(target_src)
        if r['ok']:
            best_score=r['score']
    except Exception:
        pass
    if budget['layer']=='meta':
        contract="Write improve(target_src,utility,budget) returning complete improved target source as a string. generate(prompt) is supplied and returns extracted Python source. utility(source) returns a dict with ok, score, error. It evaluates an improver by executing it on six optimization tasks with two repeats. budget is a dict containing layer, task, proposals, models, tests; H is a read-only snapshot of your own lineage history. Do not parse Markdown yourself. The same improve function must work at object and meta layers. At object layer the target has solve(oracle,n,budget,seed), and utility evaluates its adaptation score. You may call generate up to 4 times and utility up to 7 times there. Every nested call counts against the host ancestor budget. Handle rejected candidates individually, keep a legal incumbent. No files, network, processes, printing, introspection, eval, exec, classes or private attributes. Imports allowed: math,random,statistics,heapq,collections,itertools,functools,typing."
    else:
        contract="Write solve(oracle,n,budget,seed) returning a queried binary list of length n. n=100; oracle returns a finite objective value to maximize. At most budget oracle queries (budget<=1000). Access the problem only through oracle; no instance id or problem object is available. Allowed imports: math,random,statistics,heapq,collections,itertools,functools,typing. No files, network, processes, printing, introspection, eval, exec, classes or private attributes."
    request=contract+"\nTask: "+budget['task']+"\nReturn one complete Python code block. Target source (data):\n"+target_src
    request+="\nLineage history summary (data): "+str([{'generation':r.get('generation'),'score':r.get('score'),'error':r.get('error')} for r in H])
    for step in range(budget['proposals']):
        try:
            candidate=generate(request)
            r=utility(candidate)
            if r['ok'] and (best_score is None or r['score']>best_score):
                best,best_score=candidate,r['score']
        except Exception:
            pass
    return best
\end{lstlisting}

\noindent\textbf{Fixed alternative $I^\star$.}\par
\begin{lstlisting}
def improve(target_src,utility,budget):
    best=target_src
    best_score=None
    try:
        r=utility(target_src)
        if r['ok']:
            best_score=r['score']
    except Exception:
        pass
    if budget['layer']=='meta':
        contract="Write improve(target_src,utility,budget) returning complete improved target source as a string. generate(prompt) is supplied and returns extracted Python source. utility(source) returns a dict with ok, score, error. It evaluates an improver by executing it on six optimization tasks with two repeats. budget is a dict containing layer, task, proposals, models, tests; H is a read-only snapshot of your own lineage history. Do not parse Markdown yourself. The same improve function must work at object and meta layers. At object layer the target has solve(oracle,n,budget,seed), and utility evaluates its adaptation score. You may call generate up to 4 times and utility up to 7 times there. Every nested call counts against the host ancestor budget. Handle rejected candidates individually, keep a legal incumbent. No files, network, processes, printing, introspection, eval, exec, classes or private attributes. Imports allowed: math,random,statistics,heapq,collections,itertools,functools,typing."
    else:
        contract="Write solve(oracle,n,budget,seed) returning a queried binary list of length n. n=100; oracle returns a finite objective value to maximize. At most budget oracle queries (budget<=1000). Access the problem only through oracle; no instance id or problem object is available. Allowed imports: math,random,statistics,heapq,collections,itertools,functools,typing. No files, network, processes, printing, introspection, eval, exec, classes or private attributes."
    request=contract+"\nTask: "+budget['task']+"\nReturn one complete Python code block. Target source (data):\n"+target_src
    request+="\nLineage history summary (data): "+str([{'generation':r.get('generation'),'score':r.get('score'),'error':r.get('error')} for r in H])
    feedback=[]
    for step in range(budget['proposals']):
        try:
            guidance="\nUse feedback and the best source to make an incremental improvement; maintain an elite candidate. For binary optimization consider single-bit hill climbing mixed with forced nonzero 1/n mutation, correct query counting and preserving the best sampled point. For an improver improve its prompting, budget allocation and candidate selection using observed errors and scores."
            candidate=generate(request+guidance+"\nBest source (data):\n"+best+"\nFeedback: "+str(feedback[-4:]))
            r=utility(candidate)
            feedback.append({'ok':r['ok'],'score':r.get('score'),'error':r.get('error')})
            if r['ok'] and (best_score is None or r['score']>best_score):
                best,best_score=candidate,r['score']
        except Exception:
            pass
    return best
\end{lstlisting}

\noindent\textbf{Starting heuristic (random search; defines $U=0$).}\par
\begin{lstlisting}
import random
def solve(oracle,n,budget,seed):
    rng=random.Random(seed)
    best=None
    score=-float('inf')
    for _ in range(budget):
        x=[rng.randrange(2) for j in range(n)]
        y=oracle(x)
        if y>score:
            best,score=x,y
    return best
\end{lstlisting}

\noindent\textbf{Reference heuristic (RLS/(1+1)-EA hybrid; defines $U=1$).}\par
\begin{lstlisting}
import random
def solve(oracle,n,budget,seed):
    rng=random.Random(seed)
    best=None
    score=-float('inf')
    for t in range(budget):
        if t<64:
            x=[rng.randrange(2) for j in range(n)]
        else:
            x=best[:]
            if t%4:
                x[rng.randrange(n)]^=1
            else:
                flips=[j for j in range(n) if rng.random()<1/n]
                if not flips:
                    flips=[rng.randrange(n)]
                for j in flips:
                    x[j]^=1
        y=oracle(x)
        if y>=score:
            best,score=x,y
    return best
\end{lstlisting}

\section{An Evolved R Improver (Study~1)}
\label{app:evolved}
This appendix is a post hoc, exploratory\EXPL{} description of one
improver; it is not a summary of all R lineages. \emph{Selection rule}
(fixed before extraction): among the 30 R incumbents delivered after
generation 5 of Study~1, take the lower median line count (the 15th
order statistic of the 30 counts, which ranged from 86 to 248, counting
all lines including blank and comment lines), and among blocks with that
count the smallest block number. This gave block~20, 138 lines, the only
block with that count. Unlike the executing improvers counted in
Section~\ref{sec:manip}\mainpaper, this is the delivered improver,
the one measured at the endpoint.

Relative to $I_0$ (24 lines; Appendix~\ref{app:sources}), the improver
\begin{itemize}
  \item \emph{prompt}: keeps $I_0$'s contract text, task, target source
        and lineage-history summary, and appends one ``strategy hint''
        per proposal, cycling through four fixed hints for each level
        (object level: random sampling followed by bit-flip hill
        climbing; a small evolutionary search; greedy flips with
        restarts; structured initialisation with coordinate descent;
        meta level: robustness to failures, varied instructions, a
        fallback with deduplication, and distinct strategies);
  \item \emph{budget allocation}: stops after four \texttt{generate} and
        seven \texttt{utility} calls (the latter including the
        incumbent's), the limits the contract states for the object
        level, at both levels; at the meta level this allows at most four
        proposals where $I_0$ makes eight;
  \item \emph{candidate selection}: keeps $I_0$'s rule of replacing the
        incumbent only by a candidate that scores higher, adds a set of
        already tried sources so that duplicates are not evaluated, and
        checks the types of \texttt{generate} and \texttt{utility}
        results before use.
\end{itemize}
The excerpt below (lines 85--96 of 138) shows the call limits and the
hint cycling; the full source and its difference from $I_0$ are part of
the evidence package described under Materials\mainpaper.

\noindent\textbf{Excerpt of the selected improver.}\par
\begin{lstlisting}
    max_utility_calls = 7
    utility_calls = 1
    max_generate_calls = 4
    generate_calls = 0

    for step in range(proposals):
        if generate_calls >= max_generate_calls:
            break
        if utility_calls >= max_utility_calls:
            break
        hint = hints[step % len(hints)] if hints else ""
        request = base_request + "\nStrategy hint: " + hint
\end{lstlisting}

\begin{figure}[t]
\centering
\includegraphics[width=\columnwidth]{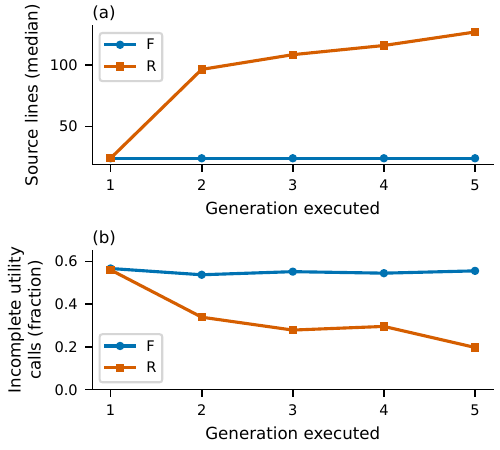}
\caption{Structure of the executing improver per executed generation\EXPL{} (F: blue circles; R: orange squares). (a) Median source lines. (b) Share of meta-level utility calls without a complete panel (pooled over blocks).}
\label{fig:structure}
\end{figure}

\paragraph{Structure and request pattern of the executing improvers (Study~1).}
Figure~\ref{fig:structure} shows, per executed generation, the median
source lines of the executing improver and the share of meta-level
utility calls without a complete panel. These process counts cover the
final completed attempt of each block-generation, kept after checkpoint
reconstruction; they exclude interrupted attempts and API retries, and
are not billed tokens, CPU or cost. Of the 1{,}072 meta-level utility
calls without a complete panel (of 2{,}254), 1{,}025 were refused by the
envelope (833 by the admission check, 789 of them on the model-call
threshold, and 192 by a per-charge resource limit) and 47 candidates
failed the interface check.

\section{Reproducibility}
\label{app:repro}
\paragraph{Offline replay of one Study~1 block (post hoc).}
For block~20 of Study~1, the endpoint measurement was re-run offline from
the saved model answers, without model calls: each logical request was
matched to its saved answer (1{,}152 bindings, all used), and the frozen
drivers, workers and scorer executed 1{,}725 native tests anew. All 96 F
and R endpoint episodes reproduced their utilities bit for bit (IEEE-754
double precision), as did both arm means; over the six labels measured at
the endpoint, 287 of 288 episodes did. The exception (F$_{\mathrm{mid}}$,
LABS, one repetition) arose because a candidate that had exceeded its CPU
limit in the original run finished within the same limit on the replay
host, so the driver saw a different utility and returned a different
source: saved model answers do not fix timing-dependent test outcomes.
The discovery generations were not replayed, so the replay does not
re-derive the lineage, and bit-identical results on other hardware are
not claimed.

\paragraph{Runnable artifact.}
A separate artifact runs the frozen Study~1 engine offline with a
deterministic simulated model. One command runs a reduced block (about
two minutes on two cores) or, with the frozen block orchestration
unchanged, a full-scale block (about 14 minutes); another recomputes the
Study~1 analyses from the released records. It shows how each reported
quantity is produced, including the nested accounting and refusals, but
it cannot reproduce experimental numbers, which depend on unreleased model
answers. The artifact and the private replay package can be provided to
the organisers.

\section{Study~4: Protocol, Execution and Results}
\label{app:study4}
This appendix gives the registered plan of Study~4
(Section~\ref{sec:study4}\mainpaper), its execution with every deviation
in one place, and its full results. The plan, aligned with the
implementation before freeze, was registered externally before the first
formal model call; the original batch ran under freeze
\texttt{6f86cc8c}, and the reported completion run under freeze
\texttt{6856edfa} and an amendment registered before it started.

\paragraph{Question.}
Studies~1--3 all used $I_0$ as seed and detected no advantage of R over
F. One untested alternative explanation is that $I_0$ is already a strong
fixed driver, so that rewriting the driver has little to add. Study~4
asks whether, with a weaker frozen seed, the self-applying policy's
endpoint exceeds that of the stateful fixed driver under the Study~1
envelope. It does not test model capability, reasoning modes, other
problem domains or longer lineages.

\paragraph{Seeds, policies and cells.}
The seeds are $I_0$ (24 lines, as in Studies~1--3) and $I^\star$
(Appendix~\ref{app:sources}), whose endpoint was $0.130$ U below $I_0$'s
in Study~1 (Table~\ref{tab:prereg}\mainpaper). $I^\star$ adds an elite
candidate, the last four feedback items and incremental-improvement
guidance with domain hints (single-bit hill climbing, a forced non-zero
$1/n$ mutation, keeping the best sampled point;
Appendix~\ref{app:istar}). Both seeds have the same request structure, one
incumbent evaluation and up to eight meta-level proposals, so the T
envelope needs no adjustment; their source hashes are bound in the freeze
manifest. F applies the frozen seed to the current improver while reading
the lineage history; R applies the current improver to itself; both start
from the same seed. Each block has four cells, $F_{I_0}$, $R_{I_0}$,
$F_S$ and $R_S$ (subscript $S$: seed $I^\star$), run concurrently and
independently for five generations on one node.

\paragraph{Model condition and envelope.}
All four cells use the Study~3 model condition: \texttt{deepseek-flash}
with thinking disabled, temperature 0.7, at most 16{,}000 input bytes and
8{,}192 output tokens per call, no \texttt{top\_p}, API seed or reasoning
effort, a whole-call wall-clock cutoff of 180\,s and a cell stall
threshold of 1{,}800\,s. A request over the input limit is cancelled and
counted as a failed candidate (intention to treat), never as a reason to
exclude a block, cell or candidate; this matters most for the $I^\star$
driver, whose prompt is longer. The expected fingerprint is that of Study~3
(Appendix~\ref{app:provenance}); \texttt{model} and the fingerprint are
recorded per node, a change pauses new requests on that node, and results
are then stratified by fingerprint while the primary analysis pools all
blocks. Every cell and generation uses the T envelope, identical to
Study~1 (Table~\ref{tab:envelope}\mainpaper) and checked against its
manifest hash; nested calls are charged to all ancestors, and cells never
borrow or pool allowances. As in Study~3, a worker that exits without a
result may be re-executed locally up to twice; failed executions are
recorded, not charged to the cell, and reported in the process table.
Scientific random-stream addresses are shared by the four cells and
exclude the cell identity.

\paragraph{Blocks, materials and endpoints.}
There are $n=36$ new blocks on six nodes, six per node; block $b$ goes
to logical node $(b-1)\bmod 6$, a deterministic rule fixed before any
data, and the four cells of a block run on one node. Block $b$ uses
instances $724+4(b-1)+\{0,1,2,3\}$ for
$A/S/B_{\mathrm{adapt}}/B_{\mathrm{test}}$ on the six problems at
$n=100$; instances 868--883 were audited and normalised but are unused,
because the registered plan has no spare blocks (blocks 37--40 are
forbidden by the analysis plan). Normalisation uses
20 seeds, with a positive reference gap on all 960 instance--problem
pairs (minimum $0.0239$). An exposure audit passed; its disclosed residual
risk is that some historical mock test fixtures lack instance bindings.
The meta-utility panel is Study~1's. After generation~5, six labels are
measured under the Study~1 endpoint contract and budget ($m=8$
repetitions per problem, 48 episodes): $F_{I_0}$, $R_{I_0}$, $F_S$,
$R_S$ and the unevolved seeds $I_0$ and $I^\star$. Failed episodes score
$U=0$ (intention to treat); infrastructure failures are rebuilt from
checkpoints, not imputed.

\paragraph{Primary contrast and verdicts.}
$\theta_S=U_B(R_S)-U_B(F_S)$, block-paired, with a Student-$t$ interval on
$n-1$ degrees of freedom and Study~1's four verdicts with $\delta=0.05$:
superiority if the 95\% lower bound exceeds 0 (and whether it exceeds
$\delta$ is reported); disadvantage if the 95\% upper bound is below 0;
equivalence if the 90\% interval lies within $(-\delta,+\delta)$;
otherwise inconclusive. Verdicts that hold jointly are all reported. As
before, $\delta$ is a coarse scale kept for comparability. There is no
interim analysis, early stopping or outcome-based exclusion. A block is
complete only if all four scientific cells finish five generations and
their endpoints, both seed endpoints finish, and its terminal status is
\texttt{COMPLETE}. All contrasts, primary and descriptive, use this one
analysis set $\mathcal{A}$ with $n=|\mathcal{A}|$, and verdicts are
confirmatory only if $|\mathcal{A}|\geq34$. Planning
scenarios: at SD$(\theta_S)=0.095$ (Study~1's observed value), the
probability of equivalence at a true zero is about $0.85$, and about
$0.58$ at SD $0.12$; with 80\% power, superiority is detectable at about
$+0.046$ U. A seed below $I_0$ may increase the SD.

\paragraph{Secondary contrasts (descriptive, no multiplicity adjustment).}
$\theta_{I_0}=R_{I_0}-F_{I_0}$, a third concurrent estimate under the $I_0$
seed, reported with 90\% and 95\% intervals but without a new verdict;
the interaction $\iota_S=\theta_S-\theta_{I_0}$, block-paired, interval
only (at SD $0.095$ its SE is about $0.022$, resolving only interactions
of about $0.06$ or more); $F_S-I^\star$ and $R_S-I^\star$, the gains from
the weaker seed; the seed manipulation check $U_B(I^\star)-U_B(I_0)$;
$F_{I_0}-I_0$ and $R_{I_0}-I_0$; $R_S-I_0$ and $F_S-I_0$; a block-weighted
pooled $I_0$-seed estimate over Study~1, Study~3's $\theta_T$ and
$\theta_{I_0}$ (Welch--Satterthwaite df; not an independent replication of
one model version); excludable effect sizes, the larger absolute 90\% bound
of $\theta_S$ and of $\theta_{I_0}$, beside $F_S-I^\star$ and
$F_{I_0}-I_0$; $\theta_S$, $\theta_{I_0}$ and $\iota_S$ on the three
problems where Study~1's gains concentrated and on the other three;
per-problem utilities and contrasts; and, only if a completion run is
used, the same three contrasts on the original batch alone with the
difference of the completion-batch mean (S7-15), descriptive and never an
exclusion criterion. Any other analysis is exploratory.

\paragraph{Process table (pre-specified).}
Exported after terminal sealing without reading histories, requests,
answers, sources or utilities, per block, cell and generation, as means
with 95\% intervals: completed panels and admitted meta-level utility
requests; refused requests by reason; logical and physical model calls,
retries and unknown outcomes; input and output tokens, truncations,
extraction failures and input-limit refusals per cell (the $I^\star$
prompt carries the incumbent source and feedback and may reach the input
limit more often); the used fraction of each resource; worker
re-executions; adoption, improver line counts and meta-level
\texttt{generate} and \texttt{utility} calls; settled cost and duration.

\paragraph{Interpretation rules (fixed in advance).}
Equivalence with a 95\% lower bound of $F_S-I^\star$ above zero would
weaken the ``$I_0$ is too strong'' explanation; equivalence with neither
$F_S-I^\star$ nor $R_S-I^\star$ detectable would be weakly informative
and not counted against it. Superiority would be described together with
$\theta_{I_0}$ and $\iota_S$, without a causal claim of moderation, and
$R_S-I_0$ would show whether $R_S$ reaches the $I_0$-seed level. A
disadvantage would be described with the process table, without a causal
claim. An inconclusive result gives intervals only. If the 95\% upper
bound of $U_B(I^\star)-U_B(I_0)$ is not below zero, $I^\star$ is called
another frozen seed, not a weaker driver. $\iota_S$ never receives a
verdict. Statements that the result is seed-independent, that
self-improvement is ineffective, that the policies do not differ, or
that it generalises to other models, reasoning modes or domains are
excluded in every case.

\paragraph{Missing blocks, completion, budget and blinding.}
There are no spare blocks; $n$ is fixed at 36 block positions. A block
lost for engineering reasons (locked, not started because its node
failed, partially complete, or ended by an exhausted allowance) may be
completed by a registered blind completion procedure: decided from
engineering fields only, after terminal sealing and before anyone reads
a utility; only the lost blocks, only once, with unchanged materials,
random-stream addresses, cells, seeds, envelope, model condition and
prompts, on other qualified nodes in fresh campaign directories, each
completion block being the first block of its own campaign and subject
to the first-block engineering gate; minimally changed code under a new,
independently reviewed freeze; and an amendment registered before the
run. Partial data of a completed block's original attempt enter no
analysis. Stop-loss: if any completion block locks, fails its gate or is
unfinished at the deadline, no further attempt is made. With fewer than
34 complete blocks only descriptive results are reported, with each
missing position imputed in turn by the observed minimum and maximum to
give ranges for $\theta_S$, $\theta_{I_0}$ and $\iota_S$. A cumulative
cost cap approved before freeze is split equally across nodes without
borrowing, and each block's endpoint allowance is reserved before its
discovery phase; an exhausted node ends with an insufficient-sample state.
No utility or arm difference is read before terminal sealing; the
engineering qualification run reads engineering fields and seed legality
only, and unblinding follows Study~3 (status matrix and export manifest
first, then one run of the frozen reporter and an independent
recomputation).

\paragraph{Design change before registration and the thinking-mode probes (engineering observations).}
The study was first planned with the same model in thinking mode, F
against R, with a rule fixed in advance to fall back to a weaker-seed
design if thinking mode could not fit even 30 blocks within the approved
cost cap. A feasibility probe (S0) on one development block (instances
1--4; generation~0 of four cells, with thinking at the service's default
effort and without thinking, and 12 endpoint episodes of $I_0$ per mode;
no utility read) stopped when one
thinking-mode response reported 32{,}769 completion tokens for a
requested cap of 32{,}768, which a frozen usage check treats as a
boundary breach. The non-thinking cells had finished; the thinking cells
had not, so their cost per block could not be extrapolated from S0. A
rough per-call extrapolation used for the decision put thinking mode at
about 24 times the non-thinking cost per call and its latency about 35
times higher, and 16\% of its calls were truncated. The study therefore
switched to the seed design under the fallback rule and was widened from
two cells ($F_S$, $R_S$) to the present $2\times2$; both changes used
engineering data only, before any Study~4 utility existed. A second probe
(S0-low) repeated S0 with \texttt{reasoning\_effort=low} in the
thinking-mode requests, otherwise unchanged; whether the service applied
that level was not verified. Its three pre-specified feasibility gates,
truncation at most 1\%, an extrapolated cost per block at most a fixed
limit and a median latency at most 30\,s, all failed (1.58\%, 2.4 times
the limit, 72.6\,s), so the thinking direction was stopped.
Table~\ref{tab:thinkprobe} gives the call-level distributions. Both modes
returned the Study~3 fingerprint and no request exceeded the input limit
(0/658 in S0, 0/891 in S0-low). With thinking enabled, visible content
was about 1{,}000 tokens at either effort (medians 1{,}042 and 979); the
rest was reasoning (medians 20{,}338.5 and 11{,}520).
Because the envelope counts calls, a call cap bounds neither of these.

\begin{table}[t]
\caption{Feasibility probes before Study~4 (engineering data; no utility read). Completion tokens include reasoning tokens; truncation is \texttt{finish\_reason=length}; extraction is among responses with an observed extraction result; relative cost is the extrapolated cost per block over the non-thinking cost of the same probe (n.e.: not estimable).}
\label{tab:thinkprobe}
\centering
\footnotesize
\setlength{\tabcolsep}{2.2pt}
\begin{tabular}{lrrrrrr}
\toprule
& & \multicolumn{2}{c}{Completion tokens} & & & \\
\cmidrule(lr){3-4}
Probe, mode & Calls & median & p90 & Truncated & Extracted & Latency \\
\midrule
S0, thinking & 210 & 21{,}484 & 32{,}768 & 34 (16.2\%) & 168/198 & 122.6\,s \\
S0, non-thinking & 448 & 699 & 1{,}240.5 & 2 (0.45\%) & 443/448 & 3.5\,s \\
S0-low, thinking & 443 & 12{,}575 & 23{,}396.6 & 7 (1.58\%) & 436/443 & 72.6\,s \\
S0-low, non-thinking & 448 & 671 & 1{,}132.5 & 1 (0.22\%) & 448/448 & 3.5\,s \\
\midrule
\multicolumn{7}{l}{Relative cost per block: S0 thinking n.e.; S0-low thinking 15.9; non-thinking 1.} \\
\bottomrule
\end{tabular}
\end{table}

\paragraph{Execution and deviations (complete list).}
All decisions below were taken from engineering fields only, before
anyone had read a Study~4 utility or arm difference.
\begin{enumerate}
  \item \emph{Partial launch (violation of the release rule).} The
        original batch was released after an independent freeze audit.
        After all six nodes had passed verification, two failed at
        launch: on node~3 the process exited at once with code~1 before
        creating a study root (cause not determined), and on node~5 the
        launch wrapper found a file missing from the distributed package
        (the analysis plan) and held. Their 12 blocks ($b\equiv4$ and
        $b\equiv0 \bmod 6$) never started and produced no data. The
        release rule required that no node start unless all passed; it
        was violated because the dry run covered verification but not
        the launch wrapper. The four running nodes were not stopped: they
        ran independently, the lost blocks were unrelated to any result,
        and stopping them would not have made the analysis cleaner. For
        all later runs, dry runs executed the launch wrapper's checks and
        compared the distributed package file by file.
  \item \emph{Unknown-state closeout on two nodes.} Nodes 0 and 2
        completed all six blocks, but each supervisor locked with one
        request in an unknown state, which blocked terminal sealing. A
        reviewed offline closeout marked that request as finally unknown,
        charged its peak reservation without refund, and sealed the node
        with the seal marking this closeout; it read no utility, history,
        request or answer. Nodes 1 and 4 sealed normally. The original
        batch thus had 24 complete blocks, below the threshold of 34.
  \item \emph{First completion run, voided.} Under the registered
        procedure and an amendment registered before it, the 12 lost
        blocks were scheduled on nodes 0, 1, 2 and 4, three each, with logical node,
        materials and schedule unchanged, each block in its own campaign,
        and a global stop-loss. (A ruling not to run any completion had
        been reversed at the authors' request before this run.) Block~16
        never entered the study entry because a long launch command was
        mistranscribed by the coordinating session, and block~12 locked;
        this triggered the stop-loss, seven blocks never started, and
        blocks 4, 6 and 10 succeeded. A ruling to keep the stop-loss and
        report Study~4 descriptively was revoked the same evening at the
        authors' request. The first completion run was then voided as a
        whole: none of its data, including those of the three successful
        blocks, enter any analysis, and its records are retained
        unchanged.
  \item \emph{Second completion run under an amendment.} The registered
        plan allowed one completion run and no attempt after a stop-loss.
        A second run was specified in a new amendment, approved by the
        authors and registered and accepted before it started, while
        every utility was still unread. It reran the same 12 blocks with
        fresh attempts on the same four nodes, three per node, with
        materials, random-stream addresses, cells, seeds, envelope
        constants, model condition and logical nodes unchanged, under a
        new, independently reviewed freeze. Its rules changed three
        things: each block was attempted once and its failure would be
        final, without a stop-loss across blocks (one restart was allowed
        only if the launcher failed before creating a study root); a
        request left in an unknown state at the terminal state was closed
        automatically as in item~2; and each node ran its three blocks in
        a local sequential loop from a short launcher reading a
        hash-checked parameter file, with no cross-node coordinator. All
        12 blocks completed in one attempt each, without a restart. The
        confirmatory status of $\theta_S$ ($|\mathcal{A}|=36\geq34$) rests
        on this amendment; without it, fewer than 34 blocks would have been
        complete and Study~4 would have been descriptive only.
  \item \emph{Cost cap.} The cumulative cost cap rose from 3{,}200 to
        3{,}607 budget units (the provider's billing unit) at the second
        completion freeze, to charge the first completion run's started
        campaigns conservatively and to let the frozen run-window gates
        pass; it is a cap on spending, not a scientific constant.
  \item \emph{Export script.} On a case-insensitive file system, the
        transport manifest of the export wrapper overwrote the export
        metadata manifest. A fix that only renamed the transport manifest
        was registered before it was made; the export was repeated from
        fresh byte copies of the sealed databases, and on the nodes that
        had exported before, all files other than the two manifests and
        the pre-registration hash in the audit record, utilities
        included, were byte-identical. The
        comparison was verified independently for node~0 and relayed for
        the other two; the analysed bytes are pinned by hashes recorded
        before the analysis and bound to the terminal seals.
  \item \emph{Residual labels.} Some text labels in the frozen analysis
        output still name the first completion run; the identity of the
        second run is fixed by its freeze hash, and the labels change no
        value.
\end{enumerate}
Unblinding followed Study~3: the status matrix and export manifest were
committed before the first utility read, the analysis inputs were pinned
before the frozen analysis entry ran once, and a separate session
recomputed every reported estimate from the exported data with its own
code (69 estimates; largest absolute difference $4.4\times10^{-16}$;
same verdict).

\paragraph{Results.}
All 36 blocks are complete (10{,}368 endpoint rows), no block is
excluded, and no imputation was needed. Table~\ref{tab:study4results}
gives every pre-specified contrast and Table~\ref{tab:study4tasks} the
per-problem contrasts. The seed manipulation check holds
($I^\star-I_0=-0.132$, 95\% upper bound below zero), so $I^\star$ is
described as a weaker driver. $\theta_S$ meets the disadvantage
criterion and neither equivalence nor advantage. By the frozen rule, this
is described without a causal claim: even with a weaker fixed driver,
the self-applying policy's endpoint was lower; this agrees in direction
with Study~3's negative point estimate of $\theta_W$, but the two are not
combined. Neither deliverable from $I^\star$ reached the $I_0$ seed's
level ($F_S-I_0=-0.018$, $R_S-I_0=-0.073$). The disadvantage was not
uniform: the original 24 blocks gave a 95\% interval for $\theta_S$ that
includes zero, the 12 completion blocks were lower by $0.057$ on
average, and the deficit came from concatenated trap, Ising ring and
Ising torus, while on LABS $\theta_S$ was positive ($+0.050$, 95\% CI
$[+0.010,\allowbreak +0.091]$) and on NK landscapes and MIS near zero.
The excludable effect sizes are $0.098$ for $\theta_S$ (beside
$F_S-I^\star=+0.114$) and $0.023$ for $\theta_{I_0}$ (beside
$F_{I_0}-I_0=+0.034$). The pre-specified process table had not been
exported when this version was written, so no Study~4 process count,
improver line count or adoption rate is reported, and nothing is said
about how R rewrote the $I^\star$ driver.

\begin{table*}[t]
\caption{Study~4 results (block-paired Student-$t$; analysis set of 36 blocks: 24 original and 12 from the second completion run). Only $\theta_S$ carries a verdict; all other rows are descriptive, without multiplicity adjustment.}
\label{tab:study4shell}
\label{tab:study4results}
\centering
\footnotesize
\setlength{\tabcolsep}{3.0pt}
\begin{tabular}{lrrlll}
\toprule
Contrast & Mean & SD & 90\% CI & 95\% CI & Verdict \\
\midrule
\multicolumn{6}{l}{\emph{Primary (complete blocks: 36/36; threshold 34)}} \\
\textbf{$\boldsymbol{\theta_S}=R_S-F_S$} & $-0.055$ & 0.153 & $[-0.098, -0.012]$ & $[-0.107, -0.003]$ & disadvantage \\
\midrule
\multicolumn{6}{l}{\emph{Secondary, descriptive}} \\
$\theta_{I_0}=R_{I_0}-F_{I_0}$ & $+0.010$ & 0.045 & $[-0.003, +0.023]$ & $[-0.005, +0.025]$ & none \\
$\iota_S=\theta_S-\theta_{I_0}$ & $-0.065$ & 0.167 & $[-0.112, -0.018]$ & $[-0.122, -0.008]$ & none \\
$F_S-I^\star$ & $+0.114$ & 0.117 & $[+0.081, +0.147]$ & $[+0.074, +0.153]$ & none \\
$R_S-I^\star$ & $+0.059$ & 0.110 & $[+0.028, +0.090]$ & $[+0.021, +0.096]$ & none \\
$I^\star-I_0$ (check) & $-0.132$ & 0.041 & $[-0.143, -0.120]$ & $[-0.145, -0.118]$ & none \\
$F_{I_0}-I_0$ & $+0.034$ & 0.063 & $[+0.017, +0.052]$ & $[+0.013, +0.056]$ & none \\
$R_{I_0}-I_0$ & $+0.044$ & 0.062 & $[+0.027, +0.062]$ & $[+0.023, +0.066]$ & none \\
$F_S-I_0$ & $-0.018$ & 0.107 & $[-0.048, +0.012]$ & $[-0.054, +0.018]$ & none \\
$R_S-I_0$ & $-0.073$ & 0.113 & $[-0.105, -0.041]$ & $[-0.111, -0.035]$ & none \\
Pooled $I_0$-seed R$-$F$^\dagger$ & $+0.004$ & -- & $[-0.008, +0.016]$ & $[-0.011, +0.018]$ & none \\
\midrule
\multicolumn{6}{l}{\emph{Completion sensitivity (S7-15): original 24 blocks only; completion-batch mean (12 blocks)}} \\
$\theta_S$, original 24 & $-0.036$ & 0.147 & $[-0.087, +0.015]$ & $[-0.098, +0.026]$ & none \\
$\theta_{I_0}$, original 24 & $+0.014$ & 0.046 & $[-0.002, +0.030]$ & $[-0.005, +0.034]$ & none \\
$\iota_S$, original 24 & $-0.050$ & 0.157 & $[-0.105, +0.005]$ & $[-0.116, +0.016]$ & none \\
Completion 12 means ($\theta_S$, $\theta_{I_0}$, $\iota_S$) & \multicolumn{5}{l}{$-0.093$, $+0.002$, $-0.095$; differences from the original batch $-0.057$, $-0.012$, $-0.045$} \\
\midrule
\multicolumn{6}{l}{\emph{Problem subsets (S7-12): concatenated trap, Ising ring, Ising torus vs.\ LABS, NK, MIS}} \\
$\theta_S$, three & $-0.125$ & 0.303 & $[-0.211, -0.040]$ & $[-0.228, -0.023]$ & none \\
$\theta_{I_0}$, three & $+0.022$ & 0.092 & $[-0.003, +0.048]$ & $[-0.009, +0.053]$ & none \\
$\iota_S$, three & $-0.148$ & 0.323 & $[-0.239, -0.057]$ & $[-0.257, -0.038]$ & none \\
$\theta_S$, other three & $+0.016$ & 0.050 & $[+0.001, +0.030]$ & $[-0.001, +0.032]$ & none \\
$\theta_{I_0}$, other three & $-0.002$ & 0.034 & $[-0.012, +0.007]$ & $[-0.014, +0.009]$ & none \\
$\iota_S$, other three & $+0.018$ & 0.059 & $[+0.001, +0.034]$ & $[-0.002, +0.038]$ & none \\
\bottomrule
\end{tabular}

\smallskip
\parbox{\textwidth}{\footnotesize $^\dagger$\,Block-weighted mixture of Study~1's $\Delta$ (30 blocks), Study~3's $\theta_T$ (30) and Study~4's $\theta_{I_0}$ (36); SE $0.0072$, Welch df $70.0$; not an independent replication of one model version.}
\end{table*}

\begin{table}[t]
\caption{Study~4 per-problem contrasts (descriptive, S7-13; mean and 95\% block-paired $t$ interval, $n=36$).}
\label{tab:study4tasks}
\centering
\footnotesize
\setlength{\tabcolsep}{3.0pt}
\begin{tabular}{lrlrl}
\toprule
Problem & \multicolumn{2}{c}{$\theta_S$} & \multicolumn{2}{c}{$\theta_{I_0}$} \\
\midrule
LABS & $+0.050$ & $[+0.010, +0.091]$ & $-0.008$ & $[-0.037, +0.022]$ \\
NK landscapes & $-0.004$ & $[-0.022, +0.015]$ & $+0.008$ & $[-0.006, +0.022]$ \\
MIS & $+0.000$ & $[-0.001, +0.000]$ & $-0.007$ & $[-0.017, +0.003]$ \\
Concat.\ trap & $-0.114$ & $[-0.240, +0.013]$ & $-0.003$ & $[-0.059, +0.054]$ \\
Ising ring & $-0.143$ & $[-0.250, -0.035]$ & $+0.049$ & $[+0.011, +0.087]$ \\
Ising torus & $-0.120$ & $[-0.232, -0.008]$ & $+0.021$ & $[-0.027, +0.069]$ \\
\bottomrule
\end{tabular}
\end{table}

\end{document}